\documentclass{article} % For LaTeX2e
\usepackage[table]{xcolor}
\usepackage{_sty/iclr2027_conference}

\usepackage{iftex}
\ifPDFTeX
  \usepackage{times}
\else
  \usepackage{fontspec}
\fi
\usepackage{amsmath,amsfonts,bm}

\def\eqref#1{equation~\ref{#1}}
\def\1{\bm{1}}

\DeclareMathAlphabet{\mathsfit}{\encodingdefault}{\sfdefault}{m}{sl}
\SetMathAlphabet{\mathsfit}{bold}{\encodingdefault}{\sfdefault}{bx}{n}

\usepackage{hyperref}
\usepackage{url}
\usepackage{needspace}

\usepackage{booktabs}
\usepackage{graphicx}
\usepackage{pgfplots}
\pgfplotsset{compat=1.18}
\usepackage{multirow}
\usepackage{diagbox}
\usepackage{makecell}
\usepackage{pifont}
\usepackage{amsfonts}
\usepackage{amssymb}
\usepackage{subcaption}
\usepackage{wrapfig}
\usepackage{amsmath}
\usepackage{extarrows}
\usepackage{caption}
\usepackage{float}
\usepackage{algorithm}
\usepackage{algorithmic}
\usepackage{cleveref}
\usepackage{color}

\definecolor{mygray}{RGB}{230, 230, 230}

\title{\raggedright EcoVideo++: Characterizing and Exploiting Tri-dimensional Capability Boundaries for Collaborative Video Diffusion}

\author{%
Hengyi Zhang$^{1*}$ \quad Jiayu Chen$^{1*}$ \quad
Minyu Li$^{2}$ \quad Maoliang Li$^{1}$ \\
\bfseries Yongyan Liu$^{3}$ \quad Zihao Zheng$^{1}$ \quad
Guojie Luo$^{1,4}$ \quad Xiang Chen$^{1,4\dagger}$ \\[4pt]
\normalfont\small $^{1}$\,School of Computer Science, Peking University, China \\
\normalfont\small $^{2}$\,School of Information Science and Technology, Beijing Forestry University, China \\
\normalfont\small $^{3}$\,Beijing University of Posts and Telecommunications, China \\
\normalfont\small $^{4}$\,State Key Lab of Multimedia Information Processing, Peking University, China \\[3pt]
\normalfont\small $^{*}$\,Hengyi Zhang and Jiayu Chen contributed equally to this work. \\
\normalfont\small $^{\dagger}$\,Corresponding author: \texttt{xiang.chen@pku.edu.cn}
}

\iclrfinalcopy
\hypersetup{hidelinks,
pdftitle={EcoVideo++: Characterizing and Exploiting Tri-dimensional Capability Boundaries for Collaborative Video Diffusion},
pdfauthor={Hengyi Zhang, Jiayu Chen, Minyu Li, Maoliang Li, Yongyan Liu, Zihao Zheng, Guojie Luo, Xiang Chen}}

\begin{document}

\maketitle

%=======================================%
%               Sections                %
%=======================================%
% Generated by make_values.py from data.json. SHA-256 2d382bf23b1f5aa401423c8176a203cd7d508e10f661753369a266d98364b524
% m1 through m16 follow schema.tables.score_order. s denotes end-to-end seconds.
\newcommand{\EV}[2]{\csname EcoResult@#1@#2\endcsname}
\newcommand{\EVset}[3]{\expandafter\def\csname EcoResult@#1@#2\endcsname{#3}}
\EVset{T01}{m1}{0.9471}
\EVset{T01}{m2}{0.9762}
\EVset{T01}{m3}{0.9941}
\EVset{T01}{m4}{0.9743}
\EVset{T01}{m5}{0.7043}
\EVset{T01}{m6}{0.6969}
\EVset{T01}{m7}{0.7564}
\EVset{T01}{m8}{0.9101}
\EVset{T01}{m9}{0.7096}
\EVset{T01}{m10}{0.9247}
\EVset{T01}{m11}{0.9219}
\EVset{T01}{m12}{0.6570}
\EVset{T01}{m13}{0.7612}
\EVset{T01}{m14}{0.4997}
\EVset{T01}{m15}{0.5672}
\EVset{T01}{m16}{0.9350}
\EVset{T01}{quality}{0.8559}
\EVset{T01}{qualityExact}{0.8559}
\EVset{T01}{semantic}{0.7611}
\EVset{T01}{semanticExact}{0.7610625}
\EVset{T01}{total}{0.8369}
\EVset{T01}{totalExact}{0.83693250}
\EVset{T02}{m1}{0.9324}
\EVset{T02}{m2}{0.9331}
\EVset{T02}{m3}{0.9510}
\EVset{T02}{m4}{0.9369}
\EVset{T02}{m5}{0.6502}
\EVset{T02}{m6}{0.6285}
\EVset{T02}{m7}{0.7212}
\EVset{T02}{m8}{0.8765}
\EVset{T02}{m9}{0.6738}
\EVset{T02}{m10}{0.8840}
\EVset{T02}{m11}{0.8670}
\EVset{T02}{m12}{0.6289}
\EVset{T02}{m13}{0.7394}
\EVset{T02}{m14}{0.4359}
\EVset{T02}{m15}{0.5486}
\EVset{T02}{m16}{0.8954}
\EVset{T02}{quality}{0.8184}
\EVset{T02}{qualityExact}{0.8183875}
\EVset{T02}{semantic}{0.7195}
\EVset{T02}{semanticExact}{0.7194625}
\EVset{T02}{total}{0.7986}
\EVset{T02}{totalExact}{0.79860250}
\EVset{T03}{m1}{0.8241}
\EVset{T03}{m2}{0.8503}
\EVset{T03}{m3}{0.8585}
\EVset{T03}{m4}{0.8262}
\EVset{T03}{m5}{0.3699}
\EVset{T03}{m6}{0.5412}
\EVset{T03}{m7}{0.6338}
\EVset{T03}{m8}{0.6171}
\EVset{T03}{m9}{0.3829}
\EVset{T03}{m10}{0.6494}
\EVset{T03}{m11}{0.6248}
\EVset{T03}{m12}{0.3691}
\EVset{T03}{m13}{0.4406}
\EVset{T03}{m14}{0.4396}
\EVset{T03}{m15}{0.4601}
\EVset{T03}{m16}{0.7971}
\EVset{T03}{quality}{0.7239}
\EVset{T03}{qualityExact}{0.7239125}
\EVset{T03}{semantic}{0.4867}
\EVset{T03}{semanticExact}{0.486675}
\EVset{T03}{total}{0.6765}
\EVset{T03}{totalExact}{0.67646500}
\EVset{T04}{m1}{0.9464}
\EVset{T04}{m2}{0.9468}
\EVset{T04}{m3}{0.9722}
\EVset{T04}{m4}{0.9610}
\EVset{T04}{m5}{0.6883}
\EVset{T04}{m6}{0.6592}
\EVset{T04}{m7}{0.7433}
\EVset{T04}{m8}{0.9070}
\EVset{T04}{m9}{0.7096}
\EVset{T04}{m10}{0.9272}
\EVset{T04}{m11}{0.9468}
\EVset{T04}{m12}{0.6355}
\EVset{T04}{m13}{0.7720}
\EVset{T04}{m14}{0.5270}
\EVset{T04}{m15}{0.5658}
\EVset{T04}{m16}{0.9150}
\EVset{T04}{quality}{0.8387}
\EVset{T04}{qualityExact}{0.8387125}
\EVset{T04}{semantic}{0.7642}
\EVset{T04}{semanticExact}{0.764175}
\EVset{T04}{total}{0.8238}
\EVset{T04}{totalExact}{0.82380500}
\EVset{T05}{m1}{0.8295}
\EVset{T05}{m2}{0.8557}
\EVset{T05}{m3}{0.8635}
\EVset{T05}{m4}{0.8293}
\EVset{T05}{m5}{0.3936}
\EVset{T05}{m6}{0.5453}
\EVset{T05}{m7}{0.6364}
\EVset{T05}{m8}{0.6620}
\EVset{T05}{m9}{0.3076}
\EVset{T05}{m10}{0.6119}
\EVset{T05}{m11}{0.7101}
\EVset{T05}{m12}{0.3290}
\EVset{T05}{m13}{0.5122}
\EVset{T05}{m14}{0.4547}
\EVset{T05}{m15}{0.4615}
\EVset{T05}{m16}{0.8153}
\EVset{T05}{quality}{0.7296}
\EVset{T05}{qualityExact}{0.7295625}
\EVset{T05}{semantic}{0.4976}
\EVset{T05}{semanticExact}{0.4976375}
\EVset{T05}{total}{0.6832}
\EVset{T05}{totalExact}{0.68317750}
\EVset{T06}{m1}{0.9528}
\EVset{T06}{m2}{0.9707}
\EVset{T06}{m3}{0.9858}
\EVset{T06}{m4}{0.9730}
\EVset{T06}{m5}{0.6985}
\EVset{T06}{m6}{0.6805}
\EVset{T06}{m7}{0.7576}
\EVset{T06}{m8}{0.9159}
\EVset{T06}{m9}{0.7167}
\EVset{T06}{m10}{0.9413}
\EVset{T06}{m11}{0.8838}
\EVset{T06}{m12}{0.6464}
\EVset{T06}{m13}{0.7817}
\EVset{T06}{m14}{0.4439}
\EVset{T06}{m15}{0.5726}
\EVset{T06}{m16}{0.9479}
\EVset{T06}{quality}{0.8551}
\EVset{T06}{qualityExact}{0.8551125}
\EVset{T06}{semantic}{0.7535}
\EVset{T06}{semanticExact}{0.753525}
\EVset{T06}{total}{0.8348}
\EVset{T06}{totalExact}{0.83479500}
\EVset{P1}{wins}{14}
\EVset{P1}{gap}{0.0021}
\EVset{P1}{vsSRtime}{335.78}
\EVset{P1}{vsSRscore}{0.0110}
\EVset{P1}{vsSRpct}{33.2}
\EVset{T07}{m1}{0.9869}
\EVset{T07}{m2}{0.9790}
\EVset{T07}{m3}{0.9896}
\EVset{T07}{m4}{0.9636}
\EVset{T07}{m5}{0.7345}
\EVset{T07}{m6}{0.7120}
\EVset{T07}{m7}{0.7636}
\EVset{T07}{m8}{0.9278}
\EVset{T07}{m9}{0.7872}
\EVset{T07}{m10}{0.9819}
\EVset{T07}{m11}{0.9026}
\EVset{T07}{m12}{0.7494}
\EVset{T07}{m13}{0.7858}
\EVset{T07}{m14}{0.4906}
\EVset{T07}{m15}{0.5106}
\EVset{T07}{m16}{0.9280}
\EVset{T07}{quality}{0.8542}
\EVset{T07}{qualityExact}{0.8541625}
\EVset{T07}{semantic}{0.7950}
\EVset{T07}{semanticExact}{0.794975}
\EVset{T07}{total}{0.8423}
\EVset{T07}{totalExact}{0.84232500}
\EVset{T08}{m1}{0.9342}
\EVset{T08}{m2}{0.9332}
\EVset{T08}{m3}{0.9779}
\EVset{T08}{m4}{0.9697}
\EVset{T08}{m5}{0.6616}
\EVset{T08}{m6}{0.6476}
\EVset{T08}{m7}{0.7336}
\EVset{T08}{m8}{0.8717}
\EVset{T08}{m9}{0.6921}
\EVset{T08}{m10}{0.9046}
\EVset{T08}{m11}{0.8489}
\EVset{T08}{m12}{0.6617}
\EVset{T08}{m13}{0.7154}
\EVset{T08}{m14}{0.4953}
\EVset{T08}{m15}{0.4955}
\EVset{T08}{m16}{0.9293}
\EVset{T08}{quality}{0.8276}
\EVset{T08}{qualityExact}{0.827625}
\EVset{T08}{semantic}{0.7314}
\EVset{T08}{semanticExact}{0.7314125}
\EVset{T08}{total}{0.8084}
\EVset{T08}{totalExact}{0.80838250}
\EVset{T09}{m1}{0.9309}
\EVset{T09}{m2}{0.9306}
\EVset{T09}{m3}{0.9158}
\EVset{T09}{m4}{0.9021}
\EVset{T09}{m5}{0.6472}
\EVset{T09}{m6}{0.6440}
\EVset{T09}{m7}{0.7305}
\EVset{T09}{m8}{0.8498}
\EVset{T09}{m9}{0.6583}
\EVset{T09}{m10}{0.9158}
\EVset{T09}{m11}{0.8247}
\EVset{T09}{m12}{0.6377}
\EVset{T09}{m13}{0.6942}
\EVset{T09}{m14}{0.5187}
\EVset{T09}{m15}{0.4944}
\EVset{T09}{m16}{0.8524}
\EVset{T09}{quality}{0.8001}
\EVset{T09}{qualityExact}{0.8000875}
\EVset{T09}{semantic}{0.7183}
\EVset{T09}{semanticExact}{0.7183}
\EVset{T09}{total}{0.7837}
\EVset{T09}{totalExact}{0.78373000}
\EVset{T10}{m1}{0.9522}
\EVset{T10}{m2}{0.9498}
\EVset{T10}{m3}{0.9826}
\EVset{T10}{m4}{0.9737}
\EVset{T10}{m5}{0.6972}
\EVset{T10}{m6}{0.6665}
\EVset{T10}{m7}{0.7725}
\EVset{T10}{m8}{0.9009}
\EVset{T10}{m9}{0.7264}
\EVset{T10}{m10}{0.9467}
\EVset{T10}{m11}{0.9370}
\EVset{T10}{m12}{0.6853}
\EVset{T10}{m13}{0.7504}
\EVset{T10}{m14}{0.4878}
\EVset{T10}{m15}{0.5019}
\EVset{T10}{m16}{0.9350}
\EVset{T10}{quality}{0.8418}
\EVset{T10}{qualityExact}{0.841775}
\EVset{T10}{semantic}{0.7665}
\EVset{T10}{semanticExact}{0.7664625}
\EVset{T10}{total}{0.8267}
\EVset{T10}{totalExact}{0.82671250}
\EVset{T11}{m1}{0.9351}
\EVset{T11}{m2}{0.9360}
\EVset{T11}{m3}{0.9185}
\EVset{T11}{m4}{0.9058}
\EVset{T11}{m5}{0.6674}
\EVset{T11}{m6}{0.6487}
\EVset{T11}{m7}{0.7351}
\EVset{T11}{m8}{0.8792}
\EVset{T11}{m9}{0.7123}
\EVset{T11}{m10}{0.9158}
\EVset{T11}{m11}{0.8658}
\EVset{T11}{m12}{0.6737}
\EVset{T11}{m13}{0.7233}
\EVset{T11}{m14}{0.5070}
\EVset{T11}{m15}{0.4970}
\EVset{T11}{m16}{0.8573}
\EVset{T11}{quality}{0.8042}
\EVset{T11}{qualityExact}{0.8041875}
\EVset{T11}{semantic}{0.7431}
\EVset{T11}{semanticExact}{0.7430625}
\EVset{T11}{total}{0.7920}
\EVset{T11}{totalExact}{0.79196250}
\EVset{T12}{m1}{0.9662}
\EVset{T12}{m2}{0.9710}
\EVset{T12}{m3}{0.9943}
\EVset{T12}{m4}{0.9803}
\EVset{T12}{m5}{0.7304}
\EVset{T12}{m6}{0.6907}
\EVset{T12}{m7}{0.7814}
\EVset{T12}{m8}{0.9280}
\EVset{T12}{m9}{0.7773}
\EVset{T12}{m10}{0.9512}
\EVset{T12}{m11}{0.8867}
\EVset{T12}{m12}{0.7253}
\EVset{T12}{m13}{0.7941}
\EVset{T12}{m14}{0.4692}
\EVset{T12}{m15}{0.5045}
\EVset{T12}{m16}{0.9419}
\EVset{T12}{quality}{0.8538}
\EVset{T12}{qualityExact}{0.8537875}
\EVset{T12}{semantic}{0.7828}
\EVset{T12}{semanticExact}{0.782775}
\EVset{T12}{total}{0.8396}
\EVset{T12}{totalExact}{0.83958500}
\EVset{P2}{wins}{14}
\EVset{P2}{gap}{0.0027}
\EVset{P2}{vsSRtime}{309.45}
\EVset{P2}{vsSRscore}{0.0129}
\EVset{P2}{vsSRpct}{34.4}
\EVset{T13}{m1}{0.9163}
\EVset{T13}{m2}{0.9206}
\EVset{T13}{m3}{0.9529}
\EVset{T13}{m4}{0.9343}
\EVset{T13}{m5}{0.6481}
\EVset{T13}{m6}{0.6082}
\EVset{T13}{m7}{0.6662}
\EVset{T13}{m8}{0.8387}
\EVset{T13}{m9}{0.6340}
\EVset{T13}{m10}{0.8426}
\EVset{T13}{m11}{0.9131}
\EVset{T13}{m12}{0.5928}
\EVset{T13}{m13}{0.6747}
\EVset{T13}{m14}{0.5074}
\EVset{T13}{m15}{0.5378}
\EVset{T13}{m16}{0.8346}
\EVset{T13}{quality}{0.7964}
\EVset{T13}{qualityExact}{0.7963625}
\EVset{T13}{semantic}{0.7064}
\EVset{T13}{semanticExact}{0.706425}
\EVset{T13}{total}{0.7784}
\EVset{T13}{totalExact}{0.77837500}
\EVset{T14}{m1}{0.9026}
\EVset{T14}{m2}{0.8987}
\EVset{T14}{m3}{0.9323}
\EVset{T14}{m4}{0.9210}
\EVset{T14}{m5}{0.6013}
\EVset{T14}{m6}{0.5888}
\EVset{T14}{m7}{0.6358}
\EVset{T14}{m8}{0.8108}
\EVset{T14}{m9}{0.6031}
\EVset{T14}{m10}{0.8133}
\EVset{T14}{m11}{0.8773}
\EVset{T14}{m12}{0.5514}
\EVset{T14}{m13}{0.6208}
\EVset{T14}{m14}{0.4706}
\EVset{T14}{m15}{0.5356}
\EVset{T14}{m16}{0.7271}
\EVset{T14}{quality}{0.7677}
\EVset{T14}{qualityExact}{0.7677375}
\EVset{T14}{semantic}{0.6686}
\EVset{T14}{semanticExact}{0.668575}
\EVset{T14}{total}{0.7479}
\EVset{T14}{totalExact}{0.74790500}
\EVset{T15}{m1}{0.9004}
\EVset{T15}{m2}{0.8974}
\EVset{T15}{m3}{0.9299}
\EVset{T15}{m4}{0.9201}
\EVset{T15}{m5}{0.4528}
\EVset{T15}{m6}{0.6168}
\EVset{T15}{m7}{0.6712}
\EVset{T15}{m8}{0.6874}
\EVset{T15}{m9}{0.4386}
\EVset{T15}{m10}{0.6039}
\EVset{T15}{m11}{0.7323}
\EVset{T15}{m12}{0.4162}
\EVset{T15}{m13}{0.4351}
\EVset{T15}{m14}{0.3762}
\EVset{T15}{m15}{0.5305}
\EVset{T15}{m16}{0.7515}
\EVset{T15}{quality}{0.7772}
\EVset{T15}{qualityExact}{0.777225}
\EVset{T15}{semantic}{0.5178}
\EVset{T15}{semanticExact}{0.5178125}
\EVset{T15}{total}{0.7253}
\EVset{T15}{totalExact}{0.72534250}
\EVset{T16}{m1}{0.9058}
\EVset{T16}{m2}{0.9012}
\EVset{T16}{m3}{0.9339}
\EVset{T16}{m4}{0.9239}
\EVset{T16}{m5}{0.6622}
\EVset{T16}{m6}{0.6224}
\EVset{T16}{m7}{0.6734}
\EVset{T16}{m8}{0.8135}
\EVset{T16}{m9}{0.6061}
\EVset{T16}{m10}{0.8201}
\EVset{T16}{m11}{0.8834}
\EVset{T16}{m12}{0.5576}
\EVset{T16}{m13}{0.6241}
\EVset{T16}{m14}{0.6013}
\EVset{T16}{m15}{0.5383}
\EVset{T16}{m16}{0.8170}
\EVset{T16}{quality}{0.7895}
\EVset{T16}{qualityExact}{0.7894875}
\EVset{T16}{semantic}{0.6960}
\EVset{T16}{semanticExact}{0.6960375}
\EVset{T16}{total}{0.7708}
\EVset{T16}{totalExact}{0.77079750}
\EVset{T17}{m1}{0.9062}
\EVset{T17}{m2}{0.9025}
\EVset{T17}{m3}{0.9428}
\EVset{T17}{m4}{0.9288}
\EVset{T17}{m5}{0.6745}
\EVset{T17}{m6}{0.5766}
\EVset{T17}{m7}{0.6305}
\EVset{T17}{m8}{0.6668}
\EVset{T17}{m9}{0.3994}
\EVset{T17}{m10}{0.6927}
\EVset{T17}{m11}{0.7785}
\EVset{T17}{m12}{0.3963}
\EVset{T17}{m13}{0.3407}
\EVset{T17}{m14}{0.4788}
\EVset{T17}{m15}{0.5020}
\EVset{T17}{m16}{0.7112}
\EVset{T17}{quality}{0.7626}
\EVset{T17}{qualityExact}{0.762575}
\EVset{T17}{semantic}{0.5535}
\EVset{T17}{semanticExact}{0.5534625}
\EVset{T17}{total}{0.7208}
\EVset{T17}{totalExact}{0.72075250}
\EVset{T18}{m1}{0.9250}
\EVset{T18}{m2}{0.9163}
\EVset{T18}{m3}{0.9478}
\EVset{T18}{m4}{0.9279}
\EVset{T18}{m5}{0.6077}
\EVset{T18}{m6}{0.6338}
\EVset{T18}{m7}{0.6767}
\EVset{T18}{m8}{0.8201}
\EVset{T18}{m9}{0.6150}
\EVset{T18}{m10}{0.8312}
\EVset{T18}{m11}{0.8882}
\EVset{T18}{m12}{0.5660}
\EVset{T18}{m13}{0.6294}
\EVset{T18}{m14}{0.4797}
\EVset{T18}{m15}{0.5533}
\EVset{T18}{m16}{0.8287}
\EVset{T18}{quality}{0.8012}
\EVset{T18}{qualityExact}{0.8011875}
\EVset{T18}{semantic}{0.6797}
\EVset{T18}{semanticExact}{0.6796625}
\EVset{T18}{total}{0.7769}
\EVset{T18}{totalExact}{0.77688250}
\EVset{P3}{wins}{13}
\EVset{P3}{gap}{0.0015}
\EVset{P3}{vsSRtime}{145.39}
\EVset{P3}{vsSRscore}{0.0061}
\EVset{P3}{vsSRpct}{27.9}
\EVset{T19}{total}{0.8147}
\EVset{T19}{totalExact}{0.8147}
\EVset{T20}{total}{0.8235}
\EVset{T20}{totalExact}{0.8235}
\EVset{T21}{total}{0.8127}
\EVset{T21}{totalExact}{0.8127}
\EVset{T22}{total}{0.8216}
\EVset{T22}{totalExact}{0.8216}
\EVset{T23}{total}{0.8294}
\EVset{T23}{totalExact}{0.8294}
\EVset{T24}{total}{0.8336}
\EVset{T24}{totalExact}{0.8336}
\EVset{T25}{total}{0.8232}
\EVset{T25}{totalExact}{0.8232}
\EVset{T26}{total}{0.8122}
\EVset{T26}{totalExact}{0.8122}
\EVset{T27}{total}{0.8217}
\EVset{T27}{totalExact}{0.8217}
\EVset{T28}{total}{0.8343}
\EVset{T28}{totalExact}{0.8343}
\EVset{T29}{total}{0.8234}
\EVset{T29}{totalExact}{0.8234}
\EVset{T30}{total}{0.8340}
\EVset{T30}{totalExact}{0.834}
\EVset{T31}{total}{0.8207}
\EVset{T31}{totalExact}{0.8207}
\EVset{T32}{total}{0.8189}
\EVset{T32}{totalExact}{0.8189}
\EVset{T01}{s}{1977.86}
\EVset{T01}{secondsExact}{1977.86}
\EVset{T01}{speed}{1.00}
\EVset{T01}{speedExact}{1.000000000000}
\EVset{T02}{s}{1189.61}
\EVset{T02}{secondsExact}{1189.6091529}
\EVset{T02}{speed}{1.66}
\EVset{T02}{speedExact}{1.662613300493}
\EVset{T03}{s}{1317.45}
\EVset{T03}{secondsExact}{1317.44796316}
\EVset{T03}{speed}{1.50}
\EVset{T03}{speedExact}{1.501281306972}
\EVset{T04}{s}{1010.06}
\EVset{T04}{secondsExact}{1010.05990627}
\EVset{T04}{speed}{1.96}
\EVset{T04}{speedExact}{1.958161083043}
\EVset{T05}{s}{1277.14}
\EVset{T05}{secondsExact}{1277.14188645}
\EVset{T05}{speed}{1.55}
\EVset{T05}{speedExact}{1.548661132318}
\EVset{T06}{s}{674.28}
\EVset{T06}{secondsExact}{674.28213274}
\EVset{T06}{speed}{2.93}
\EVset{T06}{speedExact}{2.933282529618}
\EVset{T07}{s}{1620.18}
\EVset{T07}{secondsExact}{1620.18}
\EVset{T07}{speed}{1.00}
\EVset{T07}{speedExact}{1.000000000000}
\EVset{T08}{s}{1010.08}
\EVset{T08}{secondsExact}{1010.07526629}
\EVset{T08}{speed}{1.60}
\EVset{T08}{speedExact}{1.604019080628}
\EVset{T09}{s}{1078.46}
\EVset{T09}{secondsExact}{1078.45809297}
\EVset{T09}{speed}{1.50}
\EVset{T09}{speedExact}{1.502311504324}
\EVset{T10}{s}{898.62}
\EVset{T10}{secondsExact}{898.61696797}
\EVset{T10}{speed}{1.80}
\EVset{T10}{speedExact}{1.802970629032}
\EVset{T11}{s}{1015.62}
\EVset{T11}{secondsExact}{1015.61666883}
\EVset{T11}{speed}{1.60}
\EVset{T11}{speedExact}{1.595267239820}
\EVset{T12}{s}{589.17}
\EVset{T12}{secondsExact}{589.16590062}
\EVset{T12}{speed}{2.75}
\EVset{T12}{speedExact}{2.749955485026}
\EVset{T13}{s}{860.25}
\EVset{T13}{secondsExact}{860.25}
\EVset{T13}{speed}{1.00}
\EVset{T13}{speedExact}{1.000000000000}
\EVset{T14}{s}{559.25}
\EVset{T14}{secondsExact}{559.24936826}
\EVset{T14}{speed}{1.54}
\EVset{T14}{speedExact}{1.538222569078}
\EVset{T15}{s}{639.76}
\EVset{T15}{secondsExact}{639.75519692}
\EVset{T15}{speed}{1.34}
\EVset{T15}{speedExact}{1.344654961994}
\EVset{T16}{s}{520.82}
\EVset{T16}{secondsExact}{520.81925517}
\EVset{T16}{speed}{1.65}
\EVset{T16}{speedExact}{1.651724646239}
\EVset{T17}{s}{610.58}
\EVset{T17}{secondsExact}{610.57696619}
\EVset{T17}{speed}{1.41}
\EVset{T17}{speedExact}{1.408913286343}
\EVset{T18}{s}{375.43}
\EVset{T18}{secondsExact}{375.4322636}
\EVset{T18}{speed}{2.29}
\EVset{T18}{speedExact}{2.291358744054}
\EVset{T19}{s}{1579.06}
\EVset{T19}{secondsExact}{1579.05754026}
\EVset{T19}{speed}{1.25}
\EVset{T19}{speedExact}{1.252557268859}
\EVset{T20}{s}{1247.08}
\EVset{T20}{secondsExact}{1247.08300273}
\EVset{T20}{speed}{1.59}
\EVset{T20}{speedExact}{1.585989060608}
\EVset{T21}{s}{640.06}
\EVset{T21}{secondsExact}{640.05637568}
\EVset{T21}{speed}{3.09}
\EVset{T21}{speedExact}{3.090134049362}
\EVset{T22}{s}{659.66}
\EVset{T22}{secondsExact}{659.6638517}
\EVset{T22}{speed}{3.00}
\EVset{T22}{speedExact}{2.998284648921}
\EVset{T23}{s}{667.50}
\EVset{T23}{secondsExact}{667.49896596}
\EVset{T23}{speed}{2.96}
\EVset{T23}{speedExact}{2.963090732516}
\EVset{T24}{s}{886.01}
\EVset{T24}{secondsExact}{886.01187759}
\EVset{T24}{speed}{2.23}
\EVset{T24}{speedExact}{2.232317703663}
\EVset{T25}{s}{657.32}
\EVset{T25}{secondsExact}{657.32072058}
\EVset{T25}{speed}{3.01}
\EVset{T25}{speedExact}{3.008972542741}
\EVset{T26}{s}{606.57}
\EVset{T26}{secondsExact}{606.5681906}
\EVset{T26}{speed}{3.26}
\EVset{T26}{speedExact}{3.260738084606}
\EVset{T27}{s}{619.43}
\EVset{T27}{secondsExact}{619.43082039}
\EVset{T27}{speed}{3.19}
\EVset{T27}{speedExact}{3.193028074959}
\EVset{T28}{s}{761.15}
\EVset{T28}{secondsExact}{761.14907138}
\EVset{T28}{speed}{2.60}
\EVset{T28}{speedExact}{2.598518574573}
\EVset{T29}{s}{629.96}
\EVset{T29}{secondsExact}{629.95954889}
\EVset{T29}{speed}{3.14}
\EVset{T29}{speedExact}{3.139661909221}
\EVset{T30}{s}{719.89}
\EVset{T30}{secondsExact}{719.88535386}
\EVset{T30}{speed}{2.75}
\EVset{T30}{speedExact}{2.747465258732}
\EVset{T31}{s}{1223.94}
\EVset{T31}{secondsExact}{1223.94195207}
\EVset{T31}{speed}{1.62}
\EVset{T31}{speedExact}{1.615975330084}
\EVset{T32}{s}{504.78}
\EVset{T32}{secondsExact}{504.77741911}
\EVset{T32}{speed}{3.92}
\EVset{T32}{speedExact}{3.918281454601}
\EVset{summary}{minGap}{0.0015}
\EVset{summary}{maxGap}{0.0027}
\EVset{summary}{teaGap}{0.0018}
\EVset{summary}{minSave}{27.9}
\EVset{summary}{maxSave}{34.4}
\EVset{summary}{cacheRatio}{2.42}
\EVset{summary}{cacheSave}{25.14}
\EVset{summary}{runs}{5}
\EVset{summary}{batch}{1}
\EVset{P1}{crossStep}{18}
\EVset{P3}{crossStep}{18}

\begin{abstract}
Diffusion Transformers (DiTs) achieve strong video generation quality but incur substantial inference costs due to repeated processing of dense spatiotemporal tokens. Existing large–small model collaboration methods reduce this cost by assigning different denoising stages to models of different capacities, while still treating the entire video uniformly at each step. We observe that the capability difference between large and small DiTs is highly non-uniform not only along the denoising trajectory, but also across temporal segments and spatial regions. Based on this observation, we propose EcoVideo++, a training-free hierarchical capacity orchestration framework that progressively allocates large-model computation at step, temporal, and spatial levels. The small model provides global predictions, while the large model selectively refines difficult regions with preserved spatiotemporal context and smooth prediction fusion. On Wan2.1, Wan2.2, and CogVideoX, EcoVideo++ achieves \EV{T18}{speed}–\EV{T06}{speed}× end-to-end speedups over large-only inference, with VBench scores \EV{summary}{minGap}–\EV{summary}{maxGap} lower.

\end{abstract}

\section{Introduction}
\label{sec:intr}

Video diffusion models (VDMs) have advanced video interaction and world modeling, demonstrating strong spatiotemporal modeling capabilities~\citep{ho2022videodiffusion,wan2025,yang2025cogvideox,nvidia2025cosmosworldfoundationmodel}. However, their substantial computational demands lead to high inference latency~\citep{zhang2025sta}. Improving inference efficiency is therefore important for their broader deployment.

To improve VDM inference efficiency, prior work has explored strategies such as caching~\citep{lv2024fastercache,liu2025teacache,zhao2024real}, distillation~\citep{zhai2024motion,yin2025causvid}, and sparse attention~\citep{xi2025sparse,zhang2025sta}. A newer approach, Collaborative Video Diffusion~\citep{cheng2025srdiffusion,xie2025ecdiff}, assigns denoising steps to models with different parameter counts from the same family that share a VAE, such as Wan2.1-14B and Wan2.1-1.3B~\citep{wan2025}. The larger model has greater modeling capacity and can handle fine texture details, but incurs higher computational cost. In contrast, the smaller model has fewer parameters and is limited to generating simpler structures.

However, these methods coordinate models through a single-dimensional switching strategy~\citep{pan2025tstitch,cheng2025srdiffusion}, leaving a central question unanswered: \textit{\textbf{where do the capability boundaries of large and small models lie? }}

In this paper, we systematically analyze the capability boundaries of large and small models to guide efficient collaboration in video generation. Specifically, we use the normalized difference between their denoising predictions under the same generation state to examine three perspectives: 

(1) \textbf{Semantics Depth}: Global semantic structure forms jointly across space and time during early high-noise denoising; tracking the model gap at the whole-video level shows that it decreases over denoising but remains high longer for complex content.

(2) \textbf{Temporal Coverage}: Since video generation jointly models multiple frames within a single video sequence, we compare the model gap across temporal segments at the same denoising step and find that it is larger in some segments than in others.

(3) \textbf{Spatial Objects}: Within each generated frame, objects and local details vary in complexity, and comparing the model gap across spatial regions shows that larger gaps concentrate around intricate objects rather than being evenly distributed.

Guided by the tri-dimensional analysis, we propose \textbf{EcoVideo++}, a training-free framework that allocates large-model computation across denoising stages, temporal segments, and spatial regions. It first determines when to transition from full-video large-model denoising to joint large--small denoising, then identifies the temporal segments and local object regions that require large-model predictions. During joint denoising, the small model predicts the video, while the large model processes selected regions with preserved spatiotemporal context. EcoVideo++ smoothly fuses their predictions to reduce large-model computation while maintaining global video consistency.

\begin{figure*}[t]
    \centering
    \includegraphics[width=5.5in]{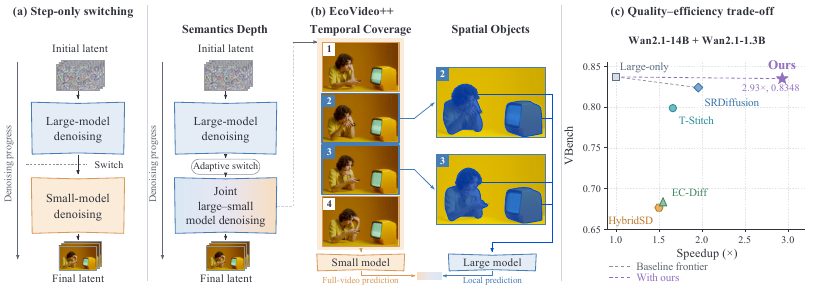}
    \caption{(a) Single-dimensional model switching. (b) EcoVideo++'s tri-dimensional collaboration space. (c) Quality--efficiency trade-offs across methods.}
    \label{fig:placeholder}
\end{figure*}

Figure~\ref{fig:placeholder}(a--b) illustrates the difference between step-wise switching and joint denoising. After a switch to the small model, a step-wise method relies on that model for the entire video. EcoVideo++ keeps the large model active in selected regions while the small model predicts the full video. On Wan2.1, EcoVideo++ achieves the highest VBench score and the largest speedup among the accelerated methods in Figure~\ref{fig:placeholder}(c).

Our main contributions are as follows:
\begin{itemize}
    \item We systematically characterize the capability boundaries between large and small VDMs from three perspectives: \textbf{Semantics Depth}, \textbf{Temporal Coverage}, and \textbf{Spatial Objects}. 

    \item Guided by these observations, we propose \textbf{EcoVideo++}, a training-free tri-dimensional collaborative video diffusion framework that selectively allocates large-model computation across denoising stages, temporal segments, and spatial regions, while preserving spatiotemporal context and smoothly fusing large--small predictions.

    \item We evaluate EcoVideo++ on three model pairs spanning Wan2.1, Wan2.2, and CogVideoX. Across these pairs, EcoVideo++ achieves \textbf{\EV{T18}{speed}--\EV{T06}{speed}$\times$} end-to-end speedups over large-only inference, with VBench scores \mbox{\textbf{\EV{summary}{minGap}--\EV{summary}{maxGap}}} lower.
\end{itemize}

\section{Preliminary}
\label{sec:preliminary}

\noindent\textbf{Video Diffusion Modeling.}
Video diffusion models generate videos by progressively denoising a VAE latent
$z_i\in\mathbb{R}^{C\times F\times H\times W}$, where $C$ is the channel count,
$F$ is the number of latent frames, and $H,W$ are the spatial dimensions~\citep{wan2025,yang2025cogvideox}.
The step index $i$ tracks the evolution of the entire video from high noise
toward finer detail. Within each state, $f$ indexes a temporal frame, while
$p$ indexes one of the $HW$ spatial tokens in that frame; we write the
corresponding token as $z_{i,f,p}\in\mathbb{R}^{C}$. The indices $i$, $f$,
and $p$ therefore locate generation at the global, temporal, and spatial
scales, respectively.

To update this structured latent, a video DiT $M$~\citep{peebles2023scalable} processes the full state
$z_i$ under condition $c$ and predicts an output for every frame and token:
\begin{equation}
u_i^{M,c}
=\mathcal{D}_M(z_i,i,c)
=\bigl(u_{i,f,p}^{M,c}\bigr)_{1\le f\le F,\;1\le p\le HW},
\label{eq:joint_video_denoising}
\end{equation}
where $\mathcal{D}_M$ denotes the denoising network. Because each output is
predicted from the full latent state, it can incorporate context across
frames and spatial positions. Classifier-free guidance (CFG) then combines
the conditional and unconditional predictions into $\widetilde u_i^M$
~\citep{ho2022classifierfree}, which the scheduler uses to obtain
$z_{i+1}$.

\paragraph{Normalized Prediction Difference.}
A large video DiT $L$ and a small video DiT $S$ from the same model family share a VAE and therefore operate in the same latent space~\citep{cheng2025srdiffusion}. Given the same state $z_i$, condition $c$, and CFG settings, they produce $\widetilde u_i^L$ and $\widetilde u_i^S$ at corresponding frame-token positions. Small differences between these predictions indicate similar denoising behavior, whereas larger differences point to potential capability boundaries between the two models. To quantify these differences at different granularities, we use
\begin{equation}
D_i(\mathcal A)=
\frac{
\operatorname{mean}_{\mathcal A}
\left|\widetilde u_i^L-\widetilde u_i^S\right|
}{
\operatorname{mean}_{\Omega}
\left|\widetilde u_i^L\right|+\varepsilon
},
\label{eq:prelim_model_discrepancy}
\end{equation}
where $\Omega$ contains all frame-token positions and $\mathcal A\subseteq\Omega$ specifies the positions of interest. Both means also average over channels, and $\varepsilon$ ensures numerical stability. Normalizing by $L$'s full-video prediction provides a consistent reference for comparing the models at step $i$. Varying $\mathcal A$ enables analysis across three dimensions: the full video across denoising steps for semantics depth, individual frames for temporal coverage, and spatial regions within frames for objects.

\begin{figure}[t]
\centering
\includegraphics[width=\linewidth]{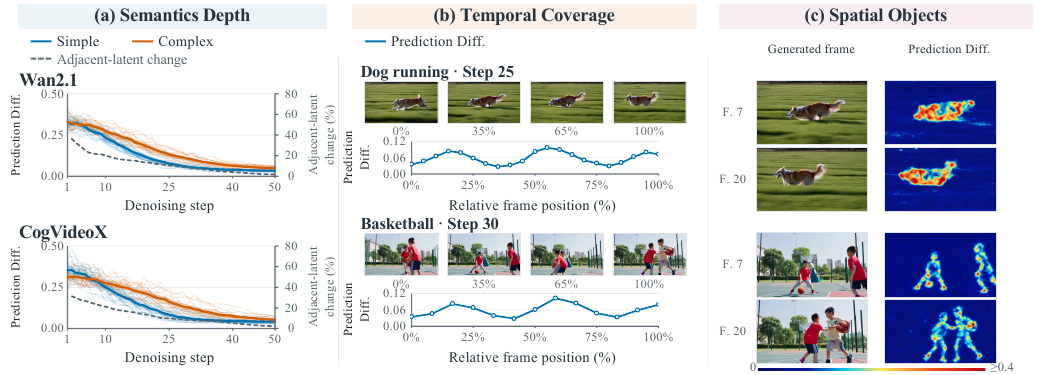}
\caption{Tri-dimensional capability gaps. Panel (a) shows curves with 95\% pointwise intervals.}
\label{fig:analysis_overview}
\end{figure}

%  using \textit{Denoising Discrepancy}
% (a) Global Semantics:
% Capability gaps are largest in early denoising and persist longer for
% complex content. (b) Temporal Coverage: Capability gaps concentrate in
% specific temporal segments. (c) Spatial Objects: Capability gaps
% concentrate around objects and local details.

\section{Tri-Dimensional Capability Boundary Analysis and Modeling}
\label{sec:anal}

We use the \textit{Normalized Prediction Difference}
(Eq.~\ref{eq:prelim_model_discrepancy}) as a unified indicator of
capability differences between large and small models across three
dimensions. The resulting analysis reveals where their capability
boundaries lie and guides the allocation of large-model computation.
The analysis protocol is detailed in Appendix~\ref{app:analysis_protocol}.

\noindent\textbf{Semantics Depth Analysis.}
Step-wise collaboration methods such as T-Stitch~\citep{pan2025tstitch} and SRDiffusion~\citep{cheng2025srdiffusion} assign
one model to the entire sample at each denoising step. Their switching
policies do not directly measure how the capability gap between the
large and small models varies with the semantic complexity of the
current content. To examine this gap, we evaluate both models at the
same state $z_i$ and compute the normalized prediction difference over
the full video:
\begin{equation}
D_i(\Omega)
=
\frac{
\operatorname{mean}_{\Omega}
\left|\widetilde u_i^L-\widetilde u_i^S\right|
}{
\operatorname{mean}_{\Omega}
\left|\widetilde u_i^L\right|+\varepsilon
}.
\label{eq:step_gap}
\end{equation}
Because global semantic structure is formed across frames and spatial
positions, averaging over $\Omega$ captures the video-wide prediction
difference at step $i$. We compute this quantity along the large-model
denoising trajectory, using the same configuration for both models.

Figure~\ref{fig:analysis_overview}(a) shows that $D_i(\Omega)$ is
larger in early denoising and decreases in later steps for both Wan2.1
and CogVideoX. We further group prompts with a single subject and
simple actions as Simple, and prompts with multiple interacting
subjects or complex actions as Complex. The mean gap narrows earlier for Simple
content. For both model pairs, it remains larger for Complex content
throughout the second half of denoising.

\textit{The capability boundary along Semantics Depth is therefore
content-dependent: the stage at which the small model's full-video
prediction approaches the large model's varies with the video.}

\begin{figure}[t]
\centering
\includegraphics[width=\linewidth]{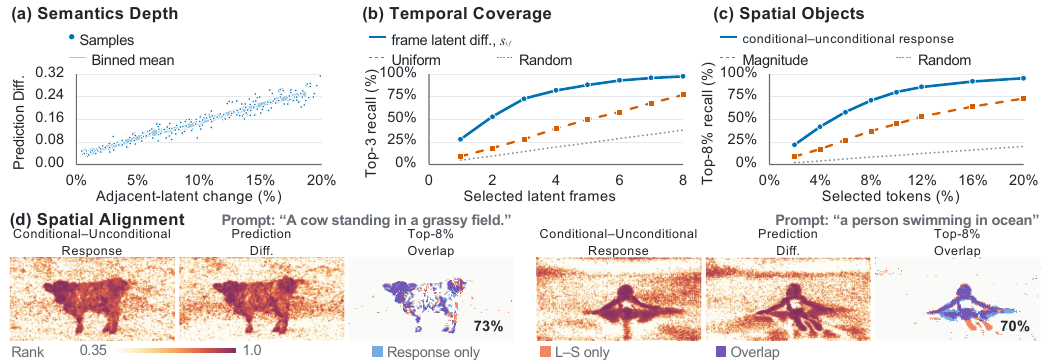}
\caption{Tri-dimensional metrics and validation of large--small model capability boundaries.}
\label{fig:modeling}
\end{figure}

To model this content-dependent boundary during inference, we track
how the large model's estimate of the video latent changes between
denoising steps. Let $\widehat z_i^L$ denote the estimate derived from
$L$'s prediction at step $i$. Unlike changes in the noisy state $z_i$,
which also reflect the noise schedule, changes between consecutive
estimates indicate how much the generated content is still being
revised. We define the normalized adjacent-latent change as
\begin{equation}
r_i =
\frac{
\operatorname{RMS}\!\left(\widehat z_i^L-\widehat z_{i-1}^L\right)
}{
\operatorname{RMS}\!\left(\widehat z_{i-1}^L\right)+\varepsilon
}.
\label{eq:adjacent_latent_change}
\end{equation}
A larger $r_i$ indicates that global semantic content is still
undergoing substantial revision. As shown in
Figure~\ref{fig:modeling}(a), larger adjacent-latent changes tend to
accompany larger whole-video normalized prediction differences
$D_i(\Omega)$. This relationship supports using $r_i$ to identify
when the content estimate has stabilized enough to transition to
joint denoising.

\noindent\textbf{Temporal Coverage Analysis.}
Once the transition to joint denoising is determined, we ask which
temporal segments still benefit from large-model predictions. The
full-video difference $D_i(\Omega)$ tracks the overall gap between the
models, but its average over frames cannot locate that gap in time.
To examine this variation at step $i$, let
$\Omega_f=\{(f,p)\mid 1\le p\le HW\}$ denote all positions in frame
$f$. The frame-wise normalized prediction difference is
\begin{equation}
D_i(\Omega_f)
=
\frac{
\operatorname{mean}_{\Omega_f}
\left|\widetilde u_i^L-\widetilde u_i^S\right|
}{
\operatorname{mean}_{\Omega}
\left|\widetilde u_i^L\right|+\varepsilon
}.
\label{eq:frame_gap}
\end{equation}
Because the frames share the same text condition,
changes in $D_i(\Omega_f)$ reveal how the prediction gap is distributed
over time. Figure~\ref{fig:analysis_overview}(b) shows that, in
the running-dog and basketball scenes, segments with larger
differences coexist with segments where the models' predictions are
closer.

\textit{The capability boundary along Temporal Coverage is
therefore segment-dependent: at the same step, different parts of a
video exhibit different large--small model gaps.}

This observation motivates selecting temporal segments for complementary
large-model predictions. Computing $D_i(\Omega_f)$ during inference,
however, would require evaluating the large model on every frame. We
therefore use the neighboring-frame latent difference as an online
selection signal:
\begin{equation}
s_{i,f}
=
\frac{1}{|\mathcal N(f)|}
\sum_{f'\in\mathcal N(f)}
\operatorname{mean}_{p,\mathrm{ch}}
\left|z_{i,f,p}-z_{i,f',p}\right|,
\label{eq:frame_signal}
\end{equation}
where $\mathcal N(f)$ contains the valid adjacent frames of frame $f$.
This signal measures local variation within the current video latent
$z_i$. As shown in Figure~\ref{fig:modeling}(b), ranking frames by
$s_{i,f}$ recalls frames with large prediction differences more
effectively than uniform or random selection. We therefore prioritize
frames with higher scores and merge adjacent selections into temporal
segments for complementary large-model predictions.

\noindent\textbf{Spatial Objects Analysis.}
Even within a selected frame, averaging over spatial positions can
conceal differences around individual objects. We therefore evaluate
the normalized prediction difference at each position $(f,p)$:
\begin{equation}
D_i\bigl(\{(f,p)\}\bigr)
=
\frac{
\operatorname{mean}_{\mathrm{ch}}
\left|\widetilde u_{i,f,p}^{L}
      -\widetilde u_{i,f,p}^{S}\right|
}{
\operatorname{mean}_{\Omega}
\left|\widetilde u_i^L\right|+\varepsilon
}.
\label{eq:token_gap}
\end{equation}
Figure~\ref{fig:analysis_overview}(c) shows larger differences around
the dog's body in the running-dog scene and around people in the
basketball scene, while the surrounding backgrounds show smaller
differences. 

\textit{The capability boundary along Spatial Objects is
therefore object-dependent: subjects and local details retain a larger
large--small model gap than other regions of the same frame.}

Since larger prediction differences concentrate around objects, we
use the small model's CFG predictions~\citep{ho2022classifierfree} to locate text-related regions
without evaluating the large model at every position. The conditional
and unconditional predictions share the same latent state, so their
difference reflects the local effect of the text condition. For a
selected temporal segment $I$, we define
\begin{equation}
\begin{aligned}
G_j(f,p)
&=
\operatorname{mean}_{\mathrm{ch}}
\left|u_{j,f,p}^{S,c}-u_{j,f,p}^{S,\varnothing}\right|,
\overline G_{j,I}(p)
&=
\frac{1}{|I|}\sum_{f\in I}G_j(f,p).
\end{aligned}
\label{eq:spatial_signal}
\end{equation}
The aggregated map $\overline G_{j,I}$ highlights positions responsive
to the prompt across the selected frames. We use current predictions
at the first joint step ($j=i$) and the cached map thereafter
($j=i-1$). Figure~\ref{fig:modeling}(c--d) shows that this signal
recalls more positions with large prediction differences than the
baselines and overlaps spatially with the large--small prediction gap,
supporting its use for selecting local large-model regions.
\section{Tri-dimensional collaborative video diffusion framework}
\label{sec:method}

\subsection{Overview}
\label{sec:method_overview}

\begin{figure}[t]
\centering
\includegraphics[width=\linewidth]{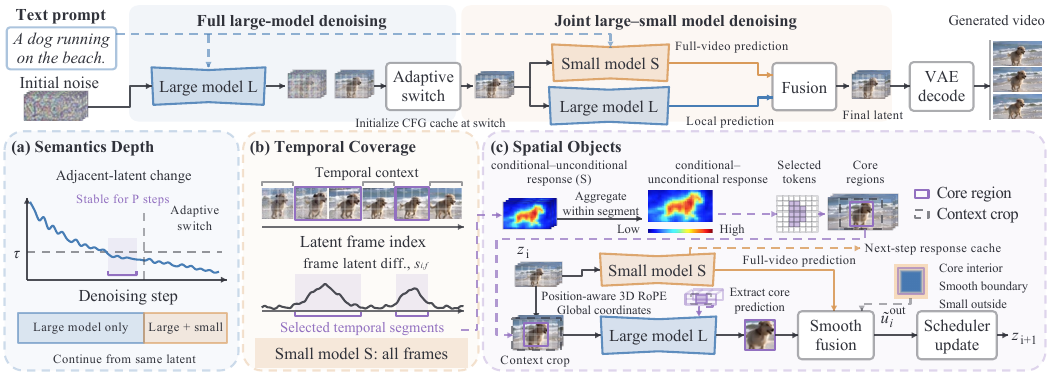}
\caption{Tri-dimensional collaborative video diffusion framework, EcoVideo++.}
\label{fig:framework_overview}
\end{figure}

The capability analysis identifies where the Normalized Prediction Difference between the large and small models remains high. Evaluating this difference during inference, however, would require full-video predictions from both models at each step. EcoVideo++ therefore uses the online signals established in that analysis to make three nested decisions: \emph{Semantics Depth} determines when to leave full-video large-model denoising, \emph{Temporal Coverage} selects the segments that receive large-model predictions, and \emph{Spatial Objects} locates regions within those segments. As shown in Figure~\ref{fig:framework_overview}, the large model initially processes the latent. After the transition, the small model predicts the full video, while the large model processes selected regions with surrounding spatiotemporal context. Their predictions are fused before a scheduler update. The framework requires no retraining.

\subsection{Semantic-aware Adaptive Transition}
\label{sec:method_parameter}

The Semantics Depth analysis shows that the whole-video model gap decreases at a content-dependent rate. A fixed switching step cannot distinguish a video whose global structure has stabilized from one whose content is still changing. We therefore use the normalized adjacent-latent change $r_i$ defined in the capability analysis. It compares the large model's estimates $\widehat z_i^L$ and $\widehat z_{i-1}^L$ at consecutive denoising steps; each is converted from the model prediction to an estimate of the clean latent. Thus, $r_i$ tracks revisions to the estimated final video rather than changes between the noisy states $z_i$ and $z_{i-1}$, which also reflect the noise schedule.

The estimate from the first full-video large-model step serves as the reference; $r_i$ is first computed after the next large-model prediction. At subsequent full-video large-model steps, a value $r_i\leq\tau$ increments a stability counter, whereas a larger value resets it. We switch only after $P$ consecutive stable values, so a brief plateau does not trigger joint denoising. The following step is $i_{\mathrm{sw}}$: its input is the latent produced by the preceding scheduler update, and the trajectory continues without restarting. From this step onward, the small model supplies a full-video prediction and the large model is reserved for selected spatiotemporal regions. If the stability condition is never met, full-video large-model denoising continues. Thus, the stage decision adapts to the current sample while preserving large-model coverage during substantial video-wide revision.

\subsection{Temporal Segment Selection}
\label{sec:method_temporal}

After the stage transition, the Temporal Coverage analysis leaves a second question: which parts of the video benefit from large-model computation at the current step? The frame-wise Normalized Prediction Difference would answer this, but computing it online would require a full-video large-model pass. Instead, we evaluate the neighboring-frame latent difference $s_{i,f}$, defined in the analysis, on the current $z_i$. The score averages the change over spatial positions and channels; an interior frame uses both adjacent frames, while a boundary frame uses its available neighbor. It therefore highlights content transitions without additional model evaluations. The analysis shows that ranking by this signal recalls frames with larger model gaps better than uniform or random.

Given frame budget $\rho_f$, we select the highest-scoring $\lceil\rho_f F\rceil$ latent frames. We then merge adjacent selections into segments, allowing each local large-model pass to model a temporal range rather than isolated frames. If the merged segments exceed the permitted number of local predictions, we rank them by their mean frame scores and retain the highest-ranked ones. Their set $\mathcal I_i$ determines where spatial selection is performed at this step. The frame budget controls the initial selection; the actual large-model input also includes the context added after spatial cores are constructed.

\subsection{Spatial Region Selection}
\label{sec:method_spatial}

The Spatial Objects analysis shows that larger model gaps concentrate around subjects and local details within a frame. For each selected segment $I\in\mathcal I_i$, we use the small model's conditional--unconditional response $\overline G_{j,I}$, defined in the analysis, to locate text-responsive positions from predictions already needed for classifier-free guidance (CFG)~\citep{ho2022classifierfree}. Aggregating the per-frame response over $I$ gives a spatial routing map shared by the segment's frames.

At the first joint step $i=i_{\mathrm{sw}}$, the small model processes the full latent and supplies the current response ($j=i$) for same-step region selection. Thereafter, the preceding step's cached per-frame response ($j=i-1$) is aggregated over the current segments $\mathcal I_i$, while the current small-model response refreshes the cache. Keeping the per-frame map allows temporal and spatial choices to change independently across steps.

For each $I$, we normalize and smooth $\overline G_{j,I}$ on the latent spatial grid, retain the highest-scoring positions under budget $\rho_s$, and expand their mask to connect nearby responses. We select the connected component with the largest cumulative response; its bounding box and temporal range $I$ define a spatiotemporal \emph{core}. The union of the cores is $K_i$, where local large-model predictions can be written back. Because $\rho_f$ and $\rho_s$ apply before bounding boxes and context expansion, they guide routing rather than determine the final crop sizes.

\subsection{Joint Denoising}
\label{sec:method_joint}

A core omits information the video DiT may need to predict its content. We therefore expand each core in time and space, clip and align the crop to valid latent and patch boundaries, and retain the original spatiotemporal coordinates for its tokens. The large model processes this context crop under the same denoising step and text condition as the small model. Only its CFG-guided predictions corresponding to the core are extracted; the context participates in computation but is not written back. Meanwhile, the small model supplies a current prediction at every frame-token position.

Finally, we blend each extracted large-model prediction with the small-model prediction. Let $\widetilde u_{i,f,p}^{L,\mathrm{local}}$ denote the core prediction and let $\alpha_i(f,p)$ equal one in the core interior and taper toward its temporal and spatial boundaries. The prediction passed to the scheduler is
\begin{equation}
\widetilde u_{i,f,p}^{\mathrm{out}}=
\begin{cases}
\widetilde u_{i,f,p}^{L}, & i<i_{\mathrm{sw}},\\[3pt]
(1-\alpha_i(f,p))\widetilde u_{i,f,p}^{S}
+\alpha_i(f,p)\widetilde u_{i,f,p}^{L,\mathrm{local}},
& i\geq i_{\mathrm{sw}},\ (f,p)\in K_i,\\[3pt]
\widetilde u_{i,f,p}^{S}, & i\geq i_{\mathrm{sw}},\ (f,p)\notin K_i.
\end{cases}
\label{eq:smooth_fusion}
\end{equation}
The boundary transition avoids an abrupt change between local large-model predictions and the surrounding small-model prediction. The scheduler then advances the latent using $\widetilde u_i^{\mathrm{out}}$ to obtain $z_{i+1}$. Appendix~\ref{app:implementation} describes implementation details. Appendix~\ref{app:budgets} reports budget sensitivity on Wan2.1.
\section{Experiments}
\subsection{Experimental Setup}
\label{sec:experiment_setup}

\paragraph{Models and baselines.}
We evaluate EcoVideo++ on three large--small model pairs from Wan2.1~\citep{wan2025}, Wan2.2~\citep{wan2025wan22}, and CogVideoX~\citep{yang2025cogvideox}. Wan2.1-14B and Wan2.2-T2V-A14B are each paired with Wan2.1-1.3B, and CogVideoX-5B is paired with CogVideoX-2B. We compare with T-Stitch~\citep{pan2025tstitch}, HybridSD~\citep{yan2024hybridsd}, SRDiffusion~\citep{cheng2025srdiffusion}, and EC-Diff~\citep{xie2025ecdiff}; large-only inference serves as the quality and latency reference. Within each pair, all methods use the same large-model checkpoint and generation settings, and collaborative methods use the same small-model checkpoint.

\paragraph{Evaluation and implementation.}
We report mean scores on the full VBench prompt set~\citep{huang2024vbench} using \EV{summary}{runs} seeds per prompt, shared across methods. We weight Quality and Semantic by 0.8 and 0.2, respectively. Table~\ref{tab:main_results} reports six of the 16 dimensions. Appendix~\ref{app:full-vbench} gives the full results. We measure end-to-end latency on a single NVIDIA H200 GPU with batch size \EV{summary}{batch}. Timing includes prompt encoding, denoising, and VAE decoding but excludes model loading and disk I/O. The default switching threshold is $\tau=0.15$ (Table~\ref{tab:ablation_threshold}).

\subsection{Main Results}

\paragraph{Generation quality and efficiency.}
Among the accelerated methods in Table~\ref{tab:main_results}, EcoVideo++ achieves the highest VBench score and the lowest end-to-end latency on all three model pairs. On Wan2.1, it scores \EV{T06}{total} on VBench with a speedup of $\EV{T06}{speed}\times$ over the large model alone. The corresponding speedups on Wan2.2 and CogVideoX are $\EV{T12}{speed}\times$ and $\EV{T18}{speed}\times$, respectively. Across the three pairs, VBench scores are \EV{summary}{minGap}--\EV{summary}{maxGap} lower than those of the large models alone. Compared with SRDiffusion, EcoVideo++ reduces latency by \EV{summary}{minSave}\%--\EV{summary}{maxSave}\% while improving the overall VBench score and both subject and background consistency. These results demonstrate a better quality--efficiency trade-off across VDM families through tri-dimensional large-model allocation.

\begin{table*}[t]
\centering
\caption{Generation quality and end-to-end efficiency across three model pairs. Speedup is relative to the corresponding large-only model. Bold marks the best result among accelerated methods.}
\label{tab:main_results}
\small
\setlength{\tabcolsep}{2pt}
\renewcommand{\arraystretch}{1.12}
\begin{tabular*}{\textwidth}{@{\extracolsep{\fill}}lrrrrrrrrr@{}}
\toprule
Method & \makecell{Subj.\\Cons. $\uparrow$} & \makecell{Back.\\Cons. $\uparrow$} & \makecell{Mot.\\Smooth. $\uparrow$} & \makecell{Aes.\\Qual. $\uparrow$} & \makecell{Img.\\Qual. $\uparrow$} & \makecell{Overall\\Cons. $\uparrow$} & VBench $\uparrow$ & \makecell{Latency\\(s) $\downarrow$} & Speedup $\uparrow$ \\
\midrule
\multicolumn{10}{l}{\textit{Wan2.1-14B + Wan2.1-1.3B}} \\
\addlinespace[2pt]
Large-only & \EV{T01}{m1} & \EV{T01}{m2} & \EV{T01}{m4} & \EV{T01}{m6} & \EV{T01}{m7} & \EV{T01}{m16} & \EV{T01}{total} & \EV{T01}{s} & $\EV{T01}{speed}\times$ \\
T-Stitch~\citeyearpar{pan2025tstitch} & \EV{T02}{m1} & \EV{T02}{m2} & \EV{T02}{m4} & \EV{T02}{m6} & \EV{T02}{m7} & \EV{T02}{m16} & \EV{T02}{total} & \EV{T02}{s} & $\EV{T02}{speed}\times$ \\
HybridSD~\citeyearpar{yan2024hybridsd} & \EV{T03}{m1} & \EV{T03}{m2} & \EV{T03}{m4} & \EV{T03}{m6} & \EV{T03}{m7} & \EV{T03}{m16} & \EV{T03}{total} & \EV{T03}{s} & $\EV{T03}{speed}\times$ \\
SRDiffusion~\citeyearpar{cheng2025srdiffusion} & \EV{T04}{m1} & \EV{T04}{m2} & \EV{T04}{m4} & \EV{T04}{m6} & \EV{T04}{m7} & \EV{T04}{m16} & \EV{T04}{total} & \EV{T04}{s} & $\EV{T04}{speed}\times$ \\
EC-Diff~\citeyearpar{xie2025ecdiff} & \EV{T05}{m1} & \EV{T05}{m2} & \EV{T05}{m4} & \EV{T05}{m6} & \EV{T05}{m7} & \EV{T05}{m16} & \EV{T05}{total} & \EV{T05}{s} & $\EV{T05}{speed}\times$ \\
\textbf{Ours} & \textbf{\EV{T06}{m1}} & \textbf{\EV{T06}{m2}} & \textbf{\EV{T06}{m4}} & \textbf{\EV{T06}{m6}} & \textbf{\EV{T06}{m7}} & \textbf{\EV{T06}{m16}} & \textbf{\EV{T06}{total}} & \textbf{\EV{T06}{s}} & $\mathbf{\EV{T06}{speed}}\times$ \\
\midrule
\multicolumn{10}{l}{\textit{Wan2.2-T2V-A14B + Wan2.1-1.3B}} \\
\addlinespace[2pt]
Large-only & \EV{T07}{m1} & \EV{T07}{m2} & \EV{T07}{m4} & \EV{T07}{m6} & \EV{T07}{m7} & \EV{T07}{m16} & \EV{T07}{total} & \EV{T07}{s} & $\EV{T07}{speed}\times$ \\
T-Stitch & \EV{T08}{m1} & \EV{T08}{m2} & \EV{T08}{m4} & \EV{T08}{m6} & \EV{T08}{m7} & \EV{T08}{m16} & \EV{T08}{total} & \EV{T08}{s} & $\EV{T08}{speed}\times$ \\
HybridSD & \EV{T09}{m1} & \EV{T09}{m2} & \EV{T09}{m4} & \EV{T09}{m6} & \EV{T09}{m7} & \EV{T09}{m16} & \EV{T09}{total} & \EV{T09}{s} & $\EV{T09}{speed}\times$ \\
SRDiffusion & \EV{T10}{m1} & \EV{T10}{m2} & \EV{T10}{m4} & \EV{T10}{m6} & \EV{T10}{m7} & \EV{T10}{m16} & \EV{T10}{total} & \EV{T10}{s} & $\EV{T10}{speed}\times$ \\
EC-Diff & \EV{T11}{m1} & \EV{T11}{m2} & \EV{T11}{m4} & \EV{T11}{m6} & \EV{T11}{m7} & \EV{T11}{m16} & \EV{T11}{total} & \EV{T11}{s} & $\EV{T11}{speed}\times$ \\
\textbf{Ours} & \textbf{\EV{T12}{m1}} & \textbf{\EV{T12}{m2}} & \textbf{\EV{T12}{m4}} & \textbf{\EV{T12}{m6}} & \textbf{\EV{T12}{m7}} & \textbf{\EV{T12}{m16}} & \textbf{\EV{T12}{total}} & \textbf{\EV{T12}{s}} & $\mathbf{\EV{T12}{speed}}\times$ \\
\midrule
\multicolumn{10}{l}{\textit{CogVideoX-5B + CogVideoX-2B}} \\
\addlinespace[2pt]
Large-only & \EV{T13}{m1} & \EV{T13}{m2} & \EV{T13}{m4} & \EV{T13}{m6} & \EV{T13}{m7} & \EV{T13}{m16} & \EV{T13}{total} & \EV{T13}{s} & $\EV{T13}{speed}\times$ \\
T-Stitch & \EV{T14}{m1} & \EV{T14}{m2} & \EV{T14}{m4} & \EV{T14}{m6} & \EV{T14}{m7} & \EV{T14}{m16} & \EV{T14}{total} & \EV{T14}{s} & $\EV{T14}{speed}\times$ \\
HybridSD & \EV{T15}{m1} & \EV{T15}{m2} & \EV{T15}{m4} & \EV{T15}{m6} & \EV{T15}{m7} & \EV{T15}{m16} & \EV{T15}{total} & \EV{T15}{s} & $\EV{T15}{speed}\times$ \\
SRDiffusion & \EV{T16}{m1} & \EV{T16}{m2} & \EV{T16}{m4} & \EV{T16}{m6} & \EV{T16}{m7} & \EV{T16}{m16} & \EV{T16}{total} & \EV{T16}{s} & $\EV{T16}{speed}\times$ \\
EC-Diff & \EV{T17}{m1} & \EV{T17}{m2} & \textbf{\EV{T17}{m4}} & \EV{T17}{m6} & \EV{T17}{m7} & \EV{T17}{m16} & \EV{T17}{total} & \EV{T17}{s} & $\EV{T17}{speed}\times$ \\
\textbf{Ours} & \textbf{\EV{T18}{m1}} & \textbf{\EV{T18}{m2}} & \EV{T18}{m4} & \textbf{\EV{T18}{m6}} & \textbf{\EV{T18}{m7}} & \textbf{\EV{T18}{m16}} & \textbf{\EV{T18}{total}} & \textbf{\EV{T18}{s}} & $\mathbf{\EV{T18}{speed}}\times$ \\
\bottomrule
\end{tabular*}
\end{table*}

\begin{figure}[t]
\centering
\includegraphics[width=\linewidth]{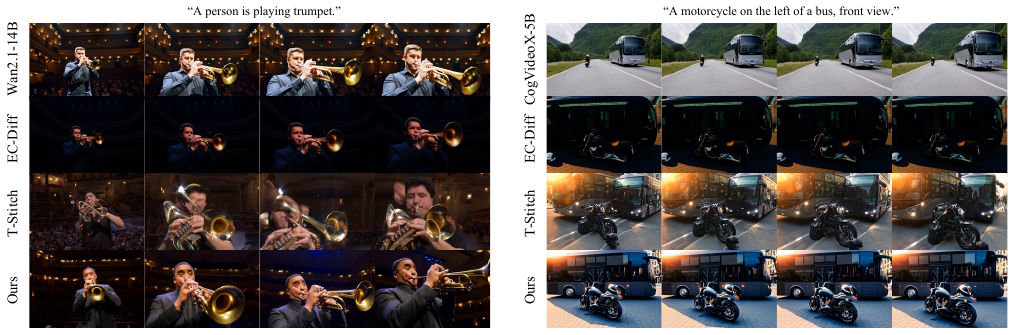}
\caption{Qualitative comparison on Wan2.1 (left) and CogVideoX (right), with four frames per method. Rows show large-only inference, EC-Diff, T-Stitch, and EcoVideo++, from top to bottom.}
\label{fig:qualitative_comparison}
\end{figure}

\paragraph{Qualitative comparison.}
Figure~\ref{fig:qualitative_comparison} illustrates how the methods handle local object structure in two scenes. In the trumpet example, T-Stitch blurs or duplicates the hand--instrument contours, and EC-Diff obscures details in deep shadow. EcoVideo++ retains a visible performer and a clearer instrument outline across the sampled frames. In the motorcycle--bus example, its vehicle shapes and wheel details are more recognizable than in the darker EC-Diff output. These examples are consistent with the subject and background consistency results and illustrate the role of complementary local large-model predictions during joint denoising.

\begin{table*}[t]
\centering
\caption{Ablation of the three online allocation metrics.}
\label{tab:ablation_routing_signals}
\small
\renewcommand{\arraystretch}{1.10}
\setlength{\tabcolsep}{6pt}
\begin{tabular}{@{}llccc@{}}
\toprule
Allocation & Method & VBench $\uparrow$ & Quality $\uparrow$ & Semantic $\uparrow$ \\
\midrule
Overall & Fixed routing & 0.7972 & 0.8173 & 0.7168 \\
& \textbf{EcoVideo++} & \textbf{\EV{T06}{total}} & \textbf{\EV{T06}{quality}} & \textbf{\EV{T06}{semantic}} \\
\midrule
Semantics Depth ($r_i$) & Fixed switching & 0.8108 & 0.8316 & 0.7274 \\
& SRDiffusion criterion~\citeyearpar{cheng2025srdiffusion} & 0.8288 & 0.8492 & 0.7473 \\
\midrule
Temporal Coverage ($s_{i,f}$) & Uniform frame selection & 0.8235 & 0.8437 & 0.7428 \\
& Optical-flow magnitude~\citeyearpar{teed2020raft} & 0.8265 & 0.8464 & 0.7468 \\
\midrule
Spatial Objects ($\overline G_{j,I}$) & Uniform token selection & 0.8102 & 0.8298 & 0.7319 \\
& Token attention entropy~\citeyearpar{zou2024toca} & 0.8216 & 0.8418 & 0.7406 \\
\bottomrule
\end{tabular}
\end{table*}

\subsection{Ablation Study}
We ablate EcoVideo++ on Wan2.1-14B paired with Wan2.1-1.3B under the protocol in Section~\ref{sec:experiment_setup}. Bold marks the best value in each metric column, excluding large-only inference.

\paragraph{Impact of collaboration granularity.}
Table~\ref{tab:ablation_granularity} compares step-level switching with two variants that also select temporal segments or both segments and spatial regions. The step-only variant uses a stricter threshold ($\tau=0.045$). Once it switches, the small model performs all remaining denoising steps. The full method uses $\tau=0.15$ and retains the large model for local refinement at every subsequent step, while the small model predicts the entire video. The three variants score \EV{T19}{total}, \EV{T20}{total}, and \EV{T06}{total} on VBench, respectively, with the full method achieving a $\EV{T06}{speed}\times$ speedup over large-only inference.

\paragraph{Context and fusion in joint denoising.}
Local large-model predictions must retain surrounding context and align with the small model's full-video prediction. Table~\ref{tab:ablation_local_fusion} compares core cropping with hard replacement against cumulative variants that add context expansion, crop-origin indexing of 3D RoPE~\citep{su2021roformer}, and smooth fusion. Context expansion supplies neighboring tokens, while smooth fusion blends local large-model predictions with the surrounding small-model prediction. The full configuration reaches \EV{T06}{total} VBench at \EV{T06}{s} seconds, compared with \EV{T21}{total} at \EV{T21}{s} seconds for core cropping with hard replacement.

\paragraph{Impact of online allocation signals.}
To test the signals, we replace one at a time while keeping the other two and matching the routing budgets. We compare the clean-latent change $r_i$ with fixed switching and the SRDiffusion criterion~\citep{cheng2025srdiffusion}; the neighboring-frame latent difference $s_{i,f}$ with uniform selection and optical-flow magnitude~\citep{teed2020raft}; and the conditional--unconditional response $\overline G_{j,I}$ with uniform token selection and token attention entropy~\citep{zou2024toca}. The full method achieves the highest VBench, Quality, and Semantic scores in Table~\ref{tab:ablation_routing_signals}. The SRDiffusion criterion scores 0.8288 VBench versus \EV{T06}{total} for EcoVideo++. Replacing all three decisions with fixed routing reduces VBench to 0.7972. Thus, the choice of signals matters even when the allocation budgets are held fixed.

\begin{table}[t]
\centering
\begin{minipage}[t]{0.49\linewidth}
\centering
\caption{Collaboration granularity. Routing dimensions are added cumulatively.}
\label{tab:ablation_granularity}
\small
\setlength{\tabcolsep}{2pt}
\begin{tabular*}{\linewidth}{@{\extracolsep{\fill}}lrrr@{}}
\toprule
Variant & VBench $\uparrow$
        & \makecell[r]{Latency(s) $\downarrow$}
        & \makecell[r]{Speedup$\uparrow$} \\
\midrule
Large-only              & \EV{T01}{total} & \EV{T01}{s} & $\EV{T01}{speed}\times$ \\
+ Step only   & \EV{T19}{total} & \EV{T19}{s} & $\EV{T19}{speed}\times$ \\
+ Temporal     & \EV{T20}{total} & \EV{T20}{s} & $\EV{T20}{speed}\times$ \\
\rowcolor{mygray}
\textbf{+ Spatial (full)}
                        & \textbf{\EV{T06}{total}} & \textbf{\EV{T06}{s}}
                        & $\mathbf{\EV{T06}{speed}}\times$ \\
\bottomrule

\end{tabular*}
\end{minipage}\hfill
\begin{minipage}[t]{0.49\linewidth}
\centering
\caption{Joint denoising. Components are added cumulatively.}
\label{tab:ablation_local_fusion}
\small
\setlength{\tabcolsep}{2pt}
\begin{tabular*}{\linewidth}{@{\extracolsep{\fill}}lrr@{}}
\toprule
Variant & VBench $\uparrow$ & \makecell[r]{Latency(s) $\downarrow$} \\
\midrule
Core crop + hard replace & \EV{T21}{total} & \textbf{\EV{T21}{s}} \\
+ Context expansion & \EV{T22}{total} & \EV{T22}{s} \\
+ Position-aware 3D RoPE & \EV{T23}{total} & \EV{T23}{s} \\
\rowcolor{mygray}
\textbf{+ Smooth fusion (full)} & \textbf{\EV{T06}{total}} & \EV{T06}{s} \\
\bottomrule
\end{tabular*}

\end{minipage}
\end{table}

\begin{figure}[!t]
\centering
\begin{minipage}[t]{0.53\linewidth}
\vspace{0pt}
\centering
\captionof{table}{Sensitivity to the switching threshold $\tau$ on Wan2.1. The shaded row marks the default. Speedups are relative to large-only inference.}
\label{tab:ablation_threshold}
\small
\renewcommand{\arraystretch}{1.74}
\setlength{\tabcolsep}{1pt}
\begin{tabular*}{\linewidth}{@{\extracolsep{\fill}}lrrrrr@{}}
\toprule
$\tau$ & \makecell{VBench\\$\uparrow$} & \makecell{Quality\\$\uparrow$} & \makecell{Semantic\\$\uparrow$} & \makecell{Latency\\(s) $\downarrow$} & \makecell{Speedup\\$\uparrow$} \\
\midrule
Large-only & \EV{T01}{total} & \EV{T01}{quality} & \EV{T01}{semantic} & \EV{T01}{s} & $\EV{T01}{speed}\times$ \\
0.10       & \EV{T24}{total} & 0.8543 & 0.7508 &  \EV{T24}{s} & $\EV{T24}{speed}\times$ \\
\rowcolor{mygray}
0.15 & \textbf{\EV{T06}{total}} & \textbf{\EV{T06}{quality}} & \textbf{\EV{T06}{semantic}} & \EV{T06}{s} & $\EV{T06}{speed}\times$ \\
0.20       & \EV{T25}{total} & 0.8419 & 0.7486 & \EV{T25}{s} & $\EV{T25}{speed}\times$ \\
0.25       & \EV{T26}{total} & 0.8328 & 0.7297 & \textbf{\EV{T26}{s}} & $\mathbf{\EV{T26}{speed}}\times$ \\
\bottomrule
\end{tabular*}

\end{minipage}\hfill
\begin{minipage}[t]{0.435\linewidth}
\vspace{0pt}
\centering
\begingroup
\input{_fig/ablation_plot_style}
\begin{tikzpicture}
\begin{axis}[ablationaxis,width=\linewidth,height=4.95cm,
xmin=590,xmax=795,ymin=0.819,ymax=0.839,
xtick={600,640,680,720,760},ytick={0.820,0.825,0.830,0.835},
yticklabel style={/pgf/number format/fixed,/pgf/number format/precision=3,/pgf/number format/zerofill},
xlabel={Latency (s)},ylabel={VBench$\uparrow$},
label style={font=\small},tick label style={font=\scriptsize},
legend style={at={(0.98,0.04)},anchor=south east,font=\scriptsize,draw=none,fill=white,cells={anchor=west}}]
\addplot[ablationblue,thick,mark=*] coordinates {(\EV{T27}{secondsExact},\EV{T27}{totalExact}) (\EV{T06}{secondsExact},\EV{T06}{totalExact}) (\EV{T28}{secondsExact},\EV{T28}{totalExact})};
\addlegendentry{Frame budget}
\addplot[ablationorange,thick,mark=square*] coordinates {(\EV{T29}{secondsExact},\EV{T29}{totalExact}) (\EV{T06}{secondsExact},\EV{T06}{totalExact}) (\EV{T30}{secondsExact},\EV{T30}{totalExact})};
\addlegendentry{Spatial budget}
\addplot[forget plot,only marks,black,mark=*,mark options={fill=white},mark size=3pt,thick] coordinates {(\EV{T06}{secondsExact},\EV{T06}{totalExact})};
\node[anchor=west,font=\scriptsize,xshift=3pt,yshift=-2pt] at (axis cs:\EV{T27}{secondsExact},\EV{T27}{totalExact}) {10\%};
\node[anchor=west,font=\scriptsize,xshift=3pt,yshift=2pt] at (axis cs:\EV{T29}{secondsExact},\EV{T29}{totalExact}) {4\%};
\node[anchor=south,font=\scriptsize,yshift=5pt] at (axis cs:\EV{T06}{secondsExact},\EV{T06}{totalExact}) {Default (15\%, 8\%)};
\node[anchor=south,font=\scriptsize,yshift=3pt] at (axis cs:\EV{T28}{secondsExact},\EV{T28}{totalExact}) {20\%};
\node[anchor=north,font=\scriptsize,yshift=-3pt] at (axis cs:\EV{T30}{secondsExact},\EV{T30}{totalExact}) {12\%};
\end{axis}
\end{tikzpicture}
\endgroup
\caption{Budget sensitivity on Wan2.1. We vary one budget at a time. The black ring marks the default.}
\label{fig:app-budgets}
\end{minipage}
\end{figure}

\paragraph{Sensitivity to the switching threshold.}
We vary the threshold $\tau$ on Wan2.1 with all other settings fixed (Table~\ref{tab:ablation_threshold}). Increasing $\tau$ from 0.10 to 0.15 reduces latency from \EV{T24}{s} to \EV{T06}{s} seconds and raises the VBench score from \EV{T24}{total} to \EV{T06}{total}. A larger threshold allows an earlier transition to joint denoising. At $\tau=0.25$, the speedup reaches $\EV{T26}{speed}\times$, but the score drops to \EV{T26}{total}. We use $\tau=0.15$ by default because it gives the highest VBench score in this sweep and a $\EV{T06}{speed}\times$ speedup.

\paragraph{Sensitivity to spatiotemporal budgets.}
Figure~\ref{fig:app-budgets} shows how the two budgets affect quality and latency on Wan2.1. With the spatial budget fixed at 8\%, increasing the frame budget from 10\% to 15\% raises VBench from \EV{T27}{total} to \EV{T06}{total}. With the frame budget fixed at 15\%, increasing the spatial budget from 4\% to 8\% raises VBench from \EV{T29}{total} to \EV{T06}{total}. Increasing either budget further adds latency without improving the score. We therefore use a frame budget of 15\% and a spatial budget of 8\% on Wan2.1. Appendix~\ref{app:budgets} reports the latency and score for each setting.

\subsection{Failure Case Analysis}
\paragraph{Camera motion.}
On Wan, the large model refines at most two spatiotemporal regions per joint step. During a rapid camera pan, motion can span the entire frame. If both regions follow a prominent subject, the small model alone must predict the moving background. Fine details in the background may then lose consistency across frames.

\paragraph{Multiple objects.}
Spatial selection depends on the small model's response to the text prompt. When the response is strong for one object but weak for another, the second object may fall outside the selected regions. Context expansion gives the large model a wider view, but we blend its predictions back into the video only inside the selected cores. Details of the second object can therefore remain unrefined.

\paragraph{Video length.}
We test 81-frame clips on Wan and 49-frame clips on CogVideoX. Temporal consistency over longer sequences remains an open question.

\section{Conclusion}
\label{sec:conclusion}

Our analysis shows that large--small VDM capability gaps vary across Semantics Depth, Temporal Coverage, and Spatial Objects. Guided by this finding, EcoVideo++ adaptively transitions from full-video large-model denoising to joint denoising. During joint denoising, the small model predicts the full video. The large model processes selected regions with their surrounding context, and we smoothly blend its local predictions with those of the small model. Across Wan2.1, Wan2.2, and CogVideoX, EcoVideo++ achieves \EV{T18}{speed}--\EV{T06}{speed}$\times$ end-to-end speedups over large-only inference, with VBench scores \EV{summary}{minGap}--\EV{summary}{maxGap} lower.
% =======================================%
% =======================================%

\section*{AI use statement}
We used ChatGPT to assist with translation, manuscript drafting and editing, literature search, clarification of methodological descriptions, feedback on ablation designs, and the interpretation and presentation of experimental results. The authors are responsible for verifying all AI-assisted material and take full responsibility for the final text, methods, experimental results, references, and conclusions.

\bibliography{_ref/3_VAR}
\bibliographystyle{iclr2027_conference}

\clearpage

\appendix
\begingroup
\raggedbottom
\ifPDFTeX
  \ifcsname C70+gbsn\endcsname
    \DeclareFontShape{C70}{gbsn}{m}{sc}{<->ssub*gbsn/m/n}{}
    \DeclareFontShape{C70}{gbsn}{b}{n}{<->ssub*gbsn/bx/n}{}
  \fi
\fi
\renewcommand{\thetable}{\Alph{section}\arabic{table}}
\renewcommand{\thefigure}{\Alph{section}\arabic{figure}}
\renewcommand{\theHtable}{appendix.\Alph{section}.\arabic{table}}
\renewcommand{\theHfigure}{appendix.\Alph{section}.\arabic{figure}}

\section{Related Work}
\label{sec:related_work}

\paragraph{Video Diffusion Models.}
Video diffusion extends image denoising architectures to jointly model appearance and temporal coherence~\citep{ho2022videodiffusion}. One line adapts pretrained image generators through temporal layers and staged video training, as in Video LDM and Stable Video Diffusion~\citep{blattmann2023align,blattmann2023stablevideo}. Latent diffusion reduces representation cost~\citep{rombach2022ldm}, while Diffusion Transformers (DiTs) provide scalable denoisers~\citep{peebles2023scalable}. Open-Sora, CogVideoX, Wan, and HunyuanVideo combine compressed spatiotemporal representations with transformer backbones and large-scale training~\citep{zheng2024opensora,yang2025cogvideox,wan2025,kong2024hunyuanvideo}. These developments improve video representations and generative capacity, but inference still repeatedly processes long token sequences. Pretrained variants with different parameter counts provide the basis for sharing this computation between large and small models.

\paragraph{Collaborative Video Diffusion.}
Collaborative diffusion distributes generation across models with different capacities. One line partitions the denoising trajectory into stages, as explored in image diffusion by T-Stitch and HybridSD~\citep{pan2025tstitch,yan2024hybridsd}. For video generation, SRDiffusion and EC-Diff use adaptive switching or handoff search to balance quality and computation through a large-to-small transition~\citep{cheng2025srdiffusion,xie2025ecdiff}. Another line partitions work across frames: EcoVideo assigns selected keyframes to a large model and reconstructs intermediate frames with a lightweight model through motion-aware interpolation~\citep{chen2026ecovideo}. These approaches reserve expensive computation for selected stages or frames. Guided by tri-dimensional capability analysis, EcoVideo++ jointly selects the denoising stages, temporal segments, and spatial object regions that receive large-model computation. During joint large--small denoising, it smoothly fuses full-video small-model predictions with local large-model predictions that preserve spatiotemporal context.

\paragraph{Efficient Video Diffusion.}
Diffusion acceleration reduces the number or cost of denoising evaluations. Fast samplers shorten the inference trajectory~\citep{song2021ddim,lu2022dpmsolver}, while distillation and consistency learning produce generators that require fewer steps~\citep{salimans2022progressive,song2023consistency}. Video-specific work addresses motion preservation through distillation~\citep{zhai2024motion} and low-latency streaming through few-step autoregressive generation~\citep{yin2025causvid,huang2025selfforcing}. A second line reuses intermediate computation across steps, from hierarchical features in image diffusion~\citep{ma2024deepcache} to attention and feature outputs in video diffusion~\citep{zhao2024real,lv2024fastercache}. Refresh policies can adapt to predicted output changes, video content, or token sensitivity~\citep{liu2025teacache,kahatapitiya2025adaptive,zou2024toca}. Sparse attention instead reduces interactions within each evaluation by exploiting spatiotemporal attention patterns and locality~\citep{xi2025sparse,zhang2025sta}, or by grouping semantically similar tokens~\citep{yang2025svg2}. These approaches improve sampling and computation within a generator; model collaboration allocates work across generators of different capacities. We examine their compatibility by combining EcoVideo++ with TeaCache in Appendix~\ref{app:compatibility}.

\clearpage

\section{Implementation Details}
\label{app:implementation}
\setcounter{table}{0}\setcounter{figure}{0}
\paragraph{Generation settings.}
We summarize the model pairs, resolutions, video lengths, and sampling steps in Table~\ref{tab:app-config}. All methods use the same generation settings within each model pair, following the evaluation protocol in Section~\ref{sec:experiment_setup}.
\begin{table}[htbp]
\centering
\caption{Model pairs and generation settings used in the main experiments.}
\label{tab:app-config}
\small
\begin{tabular*}{\linewidth}{@{\extracolsep{\fill}}lccc@{}}
\toprule
Setting & Wan2.1~\citeyearpar{wan2025} & Wan2.2~\citeyearpar{wan2025wan22} & CogVideoX~\citeyearpar{yang2025cogvideox} \\
\midrule
Large model & Wan2.1-14B & Wan2.2-T2V-A14B & CogVideoX-5B \\
Small model & Wan2.1-1.3B & Wan2.1-1.3B & CogVideoX-2B \\
Resolution & $1280\times720$ & $1280\times720$ & $720\times480$ \\
Frames & 81 & 81 & 49 \\
FPS & 16 & 16 & 8 \\
Denoising steps & 50 & 40 & 50 \\
\bottomrule
\end{tabular*}
\end{table}

Algorithm~\ref{alg:appendix-ecovideo} summarizes the inference procedure in Section~\ref{sec:method}. The large and small models operate in a shared latent space, and each denoising step produces one full-video prediction for the sampling scheduler. We use $i=1,\ldots,N$ to index the execution order, so $z_i$ is the latent before step $i$ and $z_{i+1}$ is its updated value. The algorithm uses the flow-matching parameterization of Wan~\citep{wan2025}, for which $\widehat z_{0,i}^{L}=z_i-\sigma_i\widetilde u_i^L$. Other prediction parameterizations use the corresponding scheduler conversion to obtain the clean-latent estimate.

\begin{algorithm}[!t]
\caption{EcoVideo++ inference}
\label{alg:appendix-ecovideo}
\small
\begin{algorithmic}[1]
\REQUIRE Large model $L$, small model $S$, text condition $c$, guidance scale $w$, initial latent $z_1$, sampling schedule $\{(t_i,\sigma_i)\}_{i=1}^{N}$, threshold $\tau$, patience $P$, budgets $\rho_f,\rho_s$
\ENSURE Generated video $x$
\STATE $\mathrm{stage}\leftarrow\mathrm{large}$, $q\leftarrow0$, $\hat z_{\mathrm{prev}}\leftarrow\varnothing$, $G_{\mathrm{cache}}\leftarrow\varnothing$
\FOR{$i=1,\ldots,N$}
    \IF{$\mathrm{stage}=\mathrm{large}$}
        \STATE $(u_i^{L,c},u_i^{L,\varnothing})\leftarrow L(z_i,t_i,c),\,L(z_i,t_i,\varnothing)$
        \STATE $\widetilde u_i^{\mathrm{out}}\leftarrow u_i^{L,\varnothing}+w(u_i^{L,c}-u_i^{L,\varnothing})$
        \STATE $\widehat z_{0,i}^{L}\leftarrow z_i-\sigma_i \widetilde u_i^{\mathrm{out}}$
        \IF{$\hat z_{\mathrm{prev}}\neq\varnothing$}
            \STATE $r_i\leftarrow\operatorname{RMS}(\widehat z_{0,i}^{L}-\hat z_{\mathrm{prev}})/(\operatorname{RMS}(\hat z_{\mathrm{prev}})+\varepsilon)$
            \STATE Set $q\leftarrow q+1$ if $r_i\leq\tau$, and $q\leftarrow0$ otherwise
        \ENDIF
        \STATE $\hat z_{\mathrm{prev}}\leftarrow\widehat z_{0,i}^{L}$
        \IF{$q\geq P$ and $i<N$}
            \STATE $i_{\mathrm{sw}}\leftarrow i+1$, $\mathrm{stage}\leftarrow\mathrm{joint}$ \COMMENT{effective from step $i+1$}
        \ENDIF
    \ELSE
        \IF{$G_{\mathrm{cache}}=\varnothing$}
            \STATE $(u_i^{S,c},u_i^{S,\varnothing})\leftarrow S(z_i,t_i,c),\,S(z_i,t_i,\varnothing)$
            \STATE $G_{\mathrm{cache}}\leftarrow G_i$ computed using Eq.~(\ref{eq:spatial_signal})
        \ENDIF
        \STATE Compute $s_{i,f}$ from $z_i$ using Eq.~(\ref{eq:frame_signal})
        \STATE Select the top $\rho_f$ fraction of frames and merge adjacent selections into temporal segments
        \STATE $\mathcal I_i\leftarrow$ retain up to two temporal segments ranked by their mean frame score
        \STATE $\mathcal C_i\leftarrow$ construct core regions from $\mathcal I_i$, $G_{\mathrm{cache}}$, and $\rho_s$
        \IF{$i>i_{\mathrm{sw}}$}
            \STATE $(u_i^{S,c},u_i^{S,\varnothing})\leftarrow S(z_i,t_i,c),\,S(z_i,t_i,\varnothing)$
        \ENDIF
        \STATE $\widetilde u_i^S\leftarrow u_i^{S,\varnothing}+w(u_i^{S,c}-u_i^{S,\varnothing})$; $\widetilde u_i^{\mathrm{out}}\leftarrow \widetilde u_i^S$
        \FOR{each core region $C_{i,k}\in\mathcal C_i$}
            \STATE Expand $C_{i,k}$ to a context crop $\widetilde C_{i,k}$ and obtain its global patch origin $o_{i,k}$
            \STATE Evaluate $L$ on $z_i|_{\widetilde C_{i,k}}$ with CFG and RoPE coordinates $p=o_{i,k}+u$
            \STATE Extract the local large-model prediction for the core region $\widetilde u_{i,k}^{L,\mathrm{local}}$
            \STATE $\widetilde u_i^{\mathrm{out}}|_{C_{i,k}}\leftarrow \widetilde u_i^S|_{C_{i,k}}+\alpha_{i,k}\odot(\widetilde u_{i,k}^{L,\mathrm{local}}-\widetilde u_i^S|_{C_{i,k}})$
        \ENDFOR
        \STATE Compute $G_i$ using Eq.~(\ref{eq:spatial_signal}) and cache $G_{\mathrm{cache}}\leftarrow G_i$
    \ENDIF
    \STATE $z_{i+1}\leftarrow\operatorname{SchedulerStep}(z_i,\widetilde u_i^{\mathrm{out}},t_i)$
\ENDFOR
\STATE $x\leftarrow\operatorname{VAEDecode}(z_{N+1})$
\RETURN $x$
\end{algorithmic}
\end{algorithm}

\paragraph{Stage transition and prediction convention.}
During full-video large-model denoising, the large model processes the complete latent. We compute the relative change between consecutive clean-latent estimates using Eq.~(\ref{eq:adjacent_latent_change}) and maintain a counter of consecutive values at or below $\tau$. A value above $\tau$ resets the counter. Once the counter reaches $P$, the next denoising step enters the joint large--small denoising stage, which continues for the remaining steps. The first clean-latent estimate initializes the comparison and does not count as a stable step. We set $P=2$ for all three model pairs. All fused predictions use the same classifier-free guidance convention~\citep{ho2022classifierfree}, $\widetilde u_i^M=u_i^{M,\varnothing}+w(u_i^{M,c}-u_i^{M,\varnothing})$, where $M\in\{L,S\}$ and $w$ is the guidance scale. All methods within a model pair share the same guidance schedule. The scale is $w=5$ for Wan2.1 and $w=6$ for CogVideoX. For Wan2.2, $w=4$ in the high-noise stage and $w=3$ in the low-noise stage. The spatial routing signal is computed from the conditional and unconditional predictions before this combination.

\paragraph{Initializing and updating the routing cache.}
Spatial selection uses the small-model CFG-gap map defined in Eq.~(\ref{eq:spatial_signal}). At the first joint denoising step $i=i_{\mathrm{sw}}$, we evaluate the small model on the current latent $z_i$ and timestep $t_i$ to initialize $G_i$, and use this map to select the local regions for the same step. Subsequent joint denoising steps construct their regions using the cached $G_{i-1}$. Each joint denoising step caches its current $G_i$ for the next step.

\paragraph{Selecting temporal segments and spatial object regions.}
At each joint denoising step, we compute the latent-frame scores in Eq.~(\ref{eq:frame_signal}), select the top $\rho_f$ fraction of frames, and merge adjacent selected frames into temporal segments. The Wan implementation retains at most two temporal segments, ranked by their mean frame score. Within each temporal segment, the spatial router aggregates the CFG-gap map over frames and selects high-scoring spatial locations according to $\rho_s$. A $3\times3$ average filter smooths the score map, and a $3\times3$ neighborhood expands the selection mask before connected-component extraction. The bounding box of the component with the largest summed score defines the spatial core. Combining this box with its temporal segment gives one core region, with at most two cores per step. These operations convert scattered high-score locations into compact inputs for the large model. The selection fractions are applied before bounding-box construction and context expansion, so they do not directly specify the final number of tokens processed by the large model.

\paragraph{Context and position alignment.}
Each core region is expanded by one latent frame temporally and four latent positions along each spatial axis in the Wan implementation. Crop bounds are clipped to the full latent and aligned to the model's patch grid, with a minimum spatial crop size of $8\times8$ latent positions. We retain both the global crop origin and the core's coordinates within the crop. The global origin is converted to patch coordinates and added to local token coordinates when constructing 3D RoPE~\citep{su2021roformer}, retaining the original video's spatiotemporal coordinates as described in Section~\ref{sec:method_joint}. After the large-model forward pass, we extract only the local large-model prediction for the core region. The spatiotemporal context contributes to that prediction but is not written back.

\paragraph{Smooth fusion and latent update.}
Starting from the full-video small-model prediction, we smoothly fuse each local large-model prediction into its corresponding core region according to Eq.~(\ref{eq:smooth_fusion}). The Wan implementation constructs the fusion weight as a product of one-dimensional ramps along the temporal, height, and width axes. For an axis of length $n$ and fusion width $b$, the ramp at index $j\in\{0,\ldots,n-1\}$ is $\min\{1,(j+1)/(b+1),(n-j)/(b+1)\}$. It is set to one when $b=0$ or $n\leq2b$. The respective fusion widths are 1, 2, and 2 latent positions. The resulting weight is largest in the interior and decreases toward the core boundary. Locations outside the core regions retain the small-model prediction. Finally, the scheduler advances the entire latent once using the fused prediction, and the VAE decodes the latent after the last denoising step.

\subsection{Capability Analysis Protocol}
\label{app:analysis_protocol}

\paragraph{Prompts and trajectories.}
The analyses in Figures~\ref{fig:analysis_overview} and~\ref{fig:modeling} use 40 prompts, comprising 20 Simple and 20 Complex prompts. Simple prompts describe a single subject performing a single action, without explicit interactions between multiple subjects. Complex prompts involve interactions between multiple subjects, compound actions, or explicit spatial relations. We use three seeds per prompt, yielding 120 trajectories per model pair. Figure~\ref{fig:analysis_overview}(a) presents the results for Wan2.1 and CogVideoX. For each model pair, we follow the large-only denoising trajectory and evaluate both models at the same latent state, timestep, text condition, and CFG settings.

\paragraph{Aggregation and uncertainty.}
Prompt-level resampling keeps all three seeds for each prompt together. For the bands shown in Figure~\ref{fig:analysis_overview}(a), we first average the three seeds for each prompt at each step. Within each model pair and prompt group, the 20 prompt means give a pointwise 95\% Student's $t$ interval for the group mean (19 degrees of freedom). From step 2 onward, the dashed curve shows the mean of $100r_i$ across both groups. For both model pairs, this mean first falls below 15\% at step~\EV{P1}{crossStep}. Each trajectory switches according to its own sequence of $r_i$ values and the patience parameter $P$.

\clearpage
\section{Full VBench Results}
\label{app:full-vbench}
\setcounter{table}{0}\setcounter{figure}{0}
Tables~\ref{tab:app-vbench-wan21}--\ref{tab:app-vbench-cogvideo} report all 16 VBench dimensions~\citep{huang2024vbench}, together with the Quality, Semantic, and overall VBench scores, for the three model pairs in Section~\ref{sec:experiment_setup}. In these tables, Quality averages dimensions 1--4, 6, 7, 15, and 16 in table order. Semantic averages dimensions 5 and 8--14. The overall score weights the two unrounded means by 0.8 and 0.2, respectively. We round the aggregates to four decimals only after weighting. Bold values identify the best accelerated method in each column, with large-only inference shown as a reference.

EcoVideo++ achieves the highest overall VBench and Quality scores among the evaluated accelerated methods across all three model pairs, leading in \EV{P1}{wins} of 16 individual dimensions on each Wan backbone and \EV{P3}{wins} on CogVideoX. The remaining dimensions exhibit method-specific trade-offs.
\begin{table}[H]
\centering\small
\setlength{\tabcolsep}{2pt}
\renewcommand{\arraystretch}{1.18}
\caption{Full VBench results for Wan2.1-14B paired with Wan2.1-1.3B. Higher is better for all metrics. Bold indicates the best accelerated method in each column, excluding large-only inference.}
\label{tab:app-vbench-wan21}
\begin{tabular*}{\linewidth}{@{\extracolsep{\fill}}lcccccc@{}}
\toprule
Method & \makecell{Subj.\\Cons.$\uparrow$} & \makecell{Back.\\Cons.$\uparrow$} & \makecell{Temporal\\Flicker.$\uparrow$} & \makecell{Motion\\Smooth.$\uparrow$} & \makecell{Dynamic\\Degree$\uparrow$} & \makecell{Aesthetic\\Quality$\uparrow$} \\
\midrule
Large-only & \EV{T01}{m1} & \EV{T01}{m2} & \EV{T01}{m3} & \EV{T01}{m4} & \EV{T01}{m5} & \EV{T01}{m6} \\
T-Stitch~\citep{pan2025tstitch} & \EV{T02}{m1} & \EV{T02}{m2} & \EV{T02}{m3} & \EV{T02}{m4} & \EV{T02}{m5} & \EV{T02}{m6} \\
HybridSD~\citep{yan2024hybridsd} & \EV{T03}{m1} & \EV{T03}{m2} & \EV{T03}{m3} & \EV{T03}{m4} & \EV{T03}{m5} & \EV{T03}{m6} \\
SRDiffusion~\citep{cheng2025srdiffusion} & \EV{T04}{m1} & \EV{T04}{m2} & \EV{T04}{m3} & \EV{T04}{m4} & \EV{T04}{m5} & \EV{T04}{m6} \\
EC-Diff~\citep{xie2025ecdiff} & \EV{T05}{m1} & \EV{T05}{m2} & \EV{T05}{m3} & \EV{T05}{m4} & \EV{T05}{m5} & \EV{T05}{m6} \\
\textbf{EcoVideo++} & \textbf{\EV{T06}{m1}} & \textbf{\EV{T06}{m2}} & \textbf{\EV{T06}{m3}} & \textbf{\EV{T06}{m4}} & \textbf{\EV{T06}{m5}} & \textbf{\EV{T06}{m6}} \\
\bottomrule
\end{tabular*}
\par\vspace{1.1em}
\begin{tabular*}{\linewidth}{@{\extracolsep{\fill}}lcccccc@{}}
\toprule
Method & \makecell{Imaging\\Quality$\uparrow$} & \makecell{Object\\Class$\uparrow$} & \makecell{Multiple\\Objects$\uparrow$} & \makecell{Human\\Action$\uparrow$} & \makecell{Color$\uparrow$} & \makecell{Spatial\\Relation$\uparrow$} \\
\midrule
Large-only & \EV{T01}{m7} & \EV{T01}{m8} & \EV{T01}{m9} & \EV{T01}{m10} & \EV{T01}{m11} & \EV{T01}{m12} \\
T-Stitch & \EV{T02}{m7} & \EV{T02}{m8} & \EV{T02}{m9} & \EV{T02}{m10} & \EV{T02}{m11} & \EV{T02}{m12} \\
HybridSD & \EV{T03}{m7} & \EV{T03}{m8} & \EV{T03}{m9} & \EV{T03}{m10} & \EV{T03}{m11} & \EV{T03}{m12} \\
SRDiffusion & \EV{T04}{m7} & \EV{T04}{m8} & \EV{T04}{m9} & \EV{T04}{m10} & \textbf{\EV{T04}{m11}} & \EV{T04}{m12} \\
EC-Diff & \EV{T05}{m7} & \EV{T05}{m8} & \EV{T05}{m9} & \EV{T05}{m10} & \EV{T05}{m11} & \EV{T05}{m12} \\
\textbf{EcoVideo++} & \textbf{\EV{T06}{m7}} & \textbf{\EV{T06}{m8}} & \textbf{\EV{T06}{m9}} & \textbf{\EV{T06}{m10}} & \EV{T06}{m11} & \textbf{\EV{T06}{m12}} \\
\bottomrule
\end{tabular*}
\par\vspace{1.1em}
\begin{tabular*}{\linewidth}{@{\extracolsep{\fill}}lccccccc@{}}
\toprule
Method & \makecell{Scene$\uparrow$} & \makecell{Appearance\\Style$\uparrow$} & \makecell{Temporal\\Style$\uparrow$} & \makecell{Overall\\Cons.$\uparrow$} & \makecell{Quality$\uparrow$} & \makecell{Semantic$\uparrow$} & \makecell{VBench$\uparrow$} \\
\midrule
Large-only & \EV{T01}{m13} & \EV{T01}{m14} & \EV{T01}{m15} & \EV{T01}{m16} & \EV{T01}{quality} & \EV{T01}{semantic} & \EV{T01}{total} \\
T-Stitch & \EV{T02}{m13} & \EV{T02}{m14} & \EV{T02}{m15} & \EV{T02}{m16} & \EV{T02}{quality} & \EV{T02}{semantic} & \EV{T02}{total} \\
HybridSD & \EV{T03}{m13} & \EV{T03}{m14} & \EV{T03}{m15} & \EV{T03}{m16} & \EV{T03}{quality} & \EV{T03}{semantic} & \EV{T03}{total} \\
SRDiffusion & \EV{T04}{m13} & \textbf{\EV{T04}{m14}} & \EV{T04}{m15} & \EV{T04}{m16} & \EV{T04}{quality} & \textbf{\EV{T04}{semantic}} & \EV{T04}{total} \\
EC-Diff & \EV{T05}{m13} & \EV{T05}{m14} & \EV{T05}{m15} & \EV{T05}{m16} & \EV{T05}{quality} & \EV{T05}{semantic} & \EV{T05}{total} \\
\textbf{EcoVideo++} & \textbf{\EV{T06}{m13}} & \EV{T06}{m14} & \textbf{\EV{T06}{m15}} & \textbf{\EV{T06}{m16}} & \textbf{\EV{T06}{quality}} & \EV{T06}{semantic} & \textbf{\EV{T06}{total}} \\
\bottomrule
\end{tabular*}
\end{table}

\clearpage
\begin{table}[H]
\centering\small
\setlength{\tabcolsep}{2pt}
\renewcommand{\arraystretch}{1.18}
\caption{Full VBench results for Wan2.2-T2V-A14B paired with Wan2.1-1.3B. Higher is better for all metrics. Bold indicates the best accelerated method in each column, excluding large-only inference.}
\label{tab:app-vbench-wan22}
\begin{tabular*}{\linewidth}{@{\extracolsep{\fill}}lcccccc@{}}
\toprule
Method & \makecell{Subj.\\Cons.$\uparrow$} & \makecell{Back.\\Cons.$\uparrow$} & \makecell{Temporal\\Flicker.$\uparrow$} & \makecell{Motion\\Smooth.$\uparrow$} & \makecell{Dynamic\\Degree$\uparrow$} & \makecell{Aesthetic\\Quality$\uparrow$} \\
\midrule
Large-only & \EV{T07}{m1} & \EV{T07}{m2} & \EV{T07}{m3} & \EV{T07}{m4} & \EV{T07}{m5} & \EV{T07}{m6} \\
T-Stitch & \EV{T08}{m1} & \EV{T08}{m2} & \EV{T08}{m3} & \EV{T08}{m4} & \EV{T08}{m5} & \EV{T08}{m6} \\
HybridSD & \EV{T09}{m1} & \EV{T09}{m2} & \EV{T09}{m3} & \EV{T09}{m4} & \EV{T09}{m5} & \EV{T09}{m6} \\
SRDiffusion & \EV{T10}{m1} & \EV{T10}{m2} & \EV{T10}{m3} & \EV{T10}{m4} & \EV{T10}{m5} & \EV{T10}{m6} \\
EC-Diff & \EV{T11}{m1} & \EV{T11}{m2} & \EV{T11}{m3} & \EV{T11}{m4} & \EV{T11}{m5} & \EV{T11}{m6} \\
\textbf{EcoVideo++} & \textbf{\EV{T12}{m1}} & \textbf{\EV{T12}{m2}} & \textbf{\EV{T12}{m3}} & \textbf{\EV{T12}{m4}} & \textbf{\EV{T12}{m5}} & \textbf{\EV{T12}{m6}} \\
\bottomrule
\end{tabular*}
\par\vspace{1.1em}
\begin{tabular*}{\linewidth}{@{\extracolsep{\fill}}lcccccc@{}}
\toprule
Method & \makecell{Imaging\\Quality$\uparrow$} & \makecell{Object\\Class$\uparrow$} & \makecell{Multiple\\Objects$\uparrow$} & \makecell{Human\\Action$\uparrow$} & \makecell{Color$\uparrow$} & \makecell{Spatial\\Relation$\uparrow$} \\
\midrule
Large-only & \EV{T07}{m7} & \EV{T07}{m8} & \EV{T07}{m9} & \EV{T07}{m10} & \EV{T07}{m11} & \EV{T07}{m12} \\
T-Stitch & \EV{T08}{m7} & \EV{T08}{m8} & \EV{T08}{m9} & \EV{T08}{m10} & \EV{T08}{m11} & \EV{T08}{m12} \\
HybridSD & \EV{T09}{m7} & \EV{T09}{m8} & \EV{T09}{m9} & \EV{T09}{m10} & \EV{T09}{m11} & \EV{T09}{m12} \\
SRDiffusion & \EV{T10}{m7} & \EV{T10}{m8} & \EV{T10}{m9} & \EV{T10}{m10} & \textbf{\EV{T10}{m11}} & \EV{T10}{m12} \\
EC-Diff & \EV{T11}{m7} & \EV{T11}{m8} & \EV{T11}{m9} & \EV{T11}{m10} & \EV{T11}{m11} & \EV{T11}{m12} \\
\textbf{EcoVideo++} & \textbf{\EV{T12}{m7}} & \textbf{\EV{T12}{m8}} & \textbf{\EV{T12}{m9}} & \textbf{\EV{T12}{m10}} & \EV{T12}{m11} & \textbf{\EV{T12}{m12}} \\
\bottomrule
\end{tabular*}
\par\vspace{1.1em}
\begin{tabular*}{\linewidth}{@{\extracolsep{\fill}}lccccccc@{}}
\toprule
Method & \makecell{Scene$\uparrow$} & \makecell{Appearance\\Style$\uparrow$} & \makecell{Temporal\\Style$\uparrow$} & \makecell{Overall\\Cons.$\uparrow$} & \makecell{Quality$\uparrow$} & \makecell{Semantic$\uparrow$} & \makecell{VBench$\uparrow$} \\
\midrule
Large-only & \EV{T07}{m13} & \EV{T07}{m14} & \EV{T07}{m15} & \EV{T07}{m16} & \EV{T07}{quality} & \EV{T07}{semantic} & \EV{T07}{total} \\
T-Stitch & \EV{T08}{m13} & \EV{T08}{m14} & \EV{T08}{m15} & \EV{T08}{m16} & \EV{T08}{quality} & \EV{T08}{semantic} & \EV{T08}{total} \\
HybridSD & \EV{T09}{m13} & \textbf{\EV{T09}{m14}} & \EV{T09}{m15} & \EV{T09}{m16} & \EV{T09}{quality} & \EV{T09}{semantic} & \EV{T09}{total} \\
SRDiffusion & \EV{T10}{m13} & \EV{T10}{m14} & \EV{T10}{m15} & \EV{T10}{m16} & \EV{T10}{quality} & \EV{T10}{semantic} & \EV{T10}{total} \\
EC-Diff & \EV{T11}{m13} & \EV{T11}{m14} & \EV{T11}{m15} & \EV{T11}{m16} & \EV{T11}{quality} & \EV{T11}{semantic} & \EV{T11}{total} \\
\textbf{EcoVideo++} & \textbf{\EV{T12}{m13}} & \EV{T12}{m14} & \textbf{\EV{T12}{m15}} & \textbf{\EV{T12}{m16}} & \textbf{\EV{T12}{quality}} & \textbf{\EV{T12}{semantic}} & \textbf{\EV{T12}{total}} \\
\bottomrule
\end{tabular*}
\end{table}

\clearpage
\begin{table}[H]
\centering\small
\setlength{\tabcolsep}{2pt}
\renewcommand{\arraystretch}{1.18}
\caption{Full VBench results for CogVideoX-5B paired with CogVideoX-2B. Higher is better for all metrics. Bold indicates the best accelerated method in each column, excluding large-only inference.}
\label{tab:app-vbench-cogvideo}
\begin{tabular*}{\linewidth}{@{\extracolsep{\fill}}lcccccc@{}}
\toprule
Method & \makecell{Subj.\\Cons.$\uparrow$} & \makecell{Back.\\Cons.$\uparrow$} & \makecell{Temporal\\Flicker.$\uparrow$} & \makecell{Motion\\Smooth.$\uparrow$} & \makecell{Dynamic\\Degree$\uparrow$} & \makecell{Aesthetic\\Quality$\uparrow$} \\
\midrule
Large-only & \EV{T13}{m1} & \EV{T13}{m2} & \EV{T13}{m3} & \EV{T13}{m4} & \EV{T13}{m5} & \EV{T13}{m6} \\
T-Stitch & \EV{T14}{m1} & \EV{T14}{m2} & \EV{T14}{m3} & \EV{T14}{m4} & \EV{T14}{m5} & \EV{T14}{m6} \\
HybridSD & \EV{T15}{m1} & \EV{T15}{m2} & \EV{T15}{m3} & \EV{T15}{m4} & \EV{T15}{m5} & \EV{T15}{m6} \\
SRDiffusion & \EV{T16}{m1} & \EV{T16}{m2} & \EV{T16}{m3} & \EV{T16}{m4} & \EV{T16}{m5} & \EV{T16}{m6} \\
EC-Diff & \EV{T17}{m1} & \EV{T17}{m2} & \EV{T17}{m3} & \textbf{\EV{T17}{m4}} & \textbf{\EV{T17}{m5}} & \EV{T17}{m6} \\
\textbf{EcoVideo++} & \textbf{\EV{T18}{m1}} & \textbf{\EV{T18}{m2}} & \textbf{\EV{T18}{m3}} & \EV{T18}{m4} & \EV{T18}{m5} & \textbf{\EV{T18}{m6}} \\
\bottomrule
\end{tabular*}
\par\vspace{1.1em}
\begin{tabular*}{\linewidth}{@{\extracolsep{\fill}}lcccccc@{}}
\toprule
Method & \makecell{Imaging\\Quality$\uparrow$} & \makecell{Object\\Class$\uparrow$} & \makecell{Multiple\\Objects$\uparrow$} & \makecell{Human\\Action$\uparrow$} & \makecell{Color$\uparrow$} & \makecell{Spatial\\Relation$\uparrow$} \\
\midrule
Large-only & \EV{T13}{m7} & \EV{T13}{m8} & \EV{T13}{m9} & \EV{T13}{m10} & \EV{T13}{m11} & \EV{T13}{m12} \\
T-Stitch & \EV{T14}{m7} & \EV{T14}{m8} & \EV{T14}{m9} & \EV{T14}{m10} & \EV{T14}{m11} & \EV{T14}{m12} \\
HybridSD & \EV{T15}{m7} & \EV{T15}{m8} & \EV{T15}{m9} & \EV{T15}{m10} & \EV{T15}{m11} & \EV{T15}{m12} \\
SRDiffusion & \EV{T16}{m7} & \EV{T16}{m8} & \EV{T16}{m9} & \EV{T16}{m10} & \EV{T16}{m11} & \EV{T16}{m12} \\
EC-Diff & \EV{T17}{m7} & \EV{T17}{m8} & \EV{T17}{m9} & \EV{T17}{m10} & \EV{T17}{m11} & \EV{T17}{m12} \\
\textbf{EcoVideo++} & \textbf{\EV{T18}{m7}} & \textbf{\EV{T18}{m8}} & \textbf{\EV{T18}{m9}} & \textbf{\EV{T18}{m10}} & \textbf{\EV{T18}{m11}} & \textbf{\EV{T18}{m12}} \\
\bottomrule
\end{tabular*}
\par\vspace{1.1em}
\begin{tabular*}{\linewidth}{@{\extracolsep{\fill}}lccccccc@{}}
\toprule
Method & \makecell{Scene$\uparrow$} & \makecell{Appearance\\Style$\uparrow$} & \makecell{Temporal\\Style$\uparrow$} & \makecell{Overall\\Cons.$\uparrow$} & \makecell{Quality$\uparrow$} & \makecell{Semantic$\uparrow$} & \makecell{VBench$\uparrow$} \\
\midrule
Large-only & \EV{T13}{m13} & \EV{T13}{m14} & \EV{T13}{m15} & \EV{T13}{m16} & \EV{T13}{quality} & \EV{T13}{semantic} & \EV{T13}{total} \\
T-Stitch & \EV{T14}{m13} & \EV{T14}{m14} & \EV{T14}{m15} & \EV{T14}{m16} & \EV{T14}{quality} & \EV{T14}{semantic} & \EV{T14}{total} \\
HybridSD & \EV{T15}{m13} & \EV{T15}{m14} & \EV{T15}{m15} & \EV{T15}{m16} & \EV{T15}{quality} & \EV{T15}{semantic} & \EV{T15}{total} \\
SRDiffusion & \EV{T16}{m13} & \textbf{\EV{T16}{m14}} & \EV{T16}{m15} & \EV{T16}{m16} & \EV{T16}{quality} & \textbf{\EV{T16}{semantic}} & \EV{T16}{total} \\
EC-Diff & \EV{T17}{m13} & \EV{T17}{m14} & \EV{T17}{m15} & \EV{T17}{m16} & \EV{T17}{quality} & \EV{T17}{semantic} & \EV{T17}{total} \\
\textbf{EcoVideo++} & \textbf{\EV{T18}{m13}} & \EV{T18}{m14} & \textbf{\EV{T18}{m15}} & \textbf{\EV{T18}{m16}} & \textbf{\EV{T18}{quality}} & \EV{T18}{semantic} & \textbf{\EV{T18}{total}} \\
\bottomrule
\end{tabular*}
\end{table}

\clearpage
\section{Sensitivity to Spatiotemporal Budgets}
\label{app:budgets}
\setcounter{table}{0}\setcounter{figure}{0}
We vary the frame budget $\rho_f$ and spatial budget $\rho_s$ on Wan2.1-14B paired with Wan2.1-1.3B to examine how the extent of local large-model computation affects generation quality and latency. The frame budget specifies the fraction of latent frames selected at each joint denoising step. The spatial budget specifies the fraction of high-scoring spatial locations selected within each temporal segment, before region construction and context expansion. Figure~\ref{fig:app-budgets} presents two sweeps, each varying one budget while holding the other budget and all remaining settings fixed.

\paragraph{Frame budget.}
With $\rho_s=8\%$, increasing $\rho_f$ from 10\% to 15\% raises VBench from \EV{T27}{total} to \EV{T06}{total}, while latency increases from \EV{T27}{s} to \EV{T06}{s} seconds. Increasing $\rho_f$ further to 20\% requires \EV{T28}{s} seconds and yields a VBench score of \EV{T28}{total}. Thus, expanding temporal coverage improves quality from the lowest tested budget, but the additional computation beyond 15\% does not produce a higher VBench score in this sweep.

\paragraph{Spatial budget.}
At $\rho_f=15\%$, increasing $\rho_s$ from 4\% to 8\% improves VBench from \EV{T29}{total} to \EV{T06}{total} and increases latency from \EV{T29}{s} to \EV{T06}{s} seconds. A spatial budget of 12\% takes \EV{T30}{s} seconds and obtains a score of \EV{T30}{total}. Both sweeps therefore favor the default combination of $\rho_f=15\%$ and $\rho_s=8\%$: it achieves the highest VBench score among the tested configurations, while either larger budget adds latency without improving that score. The selected fractions govern routing, whereas the actual large-model input also includes the surrounding context described in Appendix~\ref{app:implementation}.

\clearpage
  \section{More Qualitative Results}
  \label{app:qualitative}

  \begin{figure}[H]
    \centering
    \includegraphics[width=\linewidth]{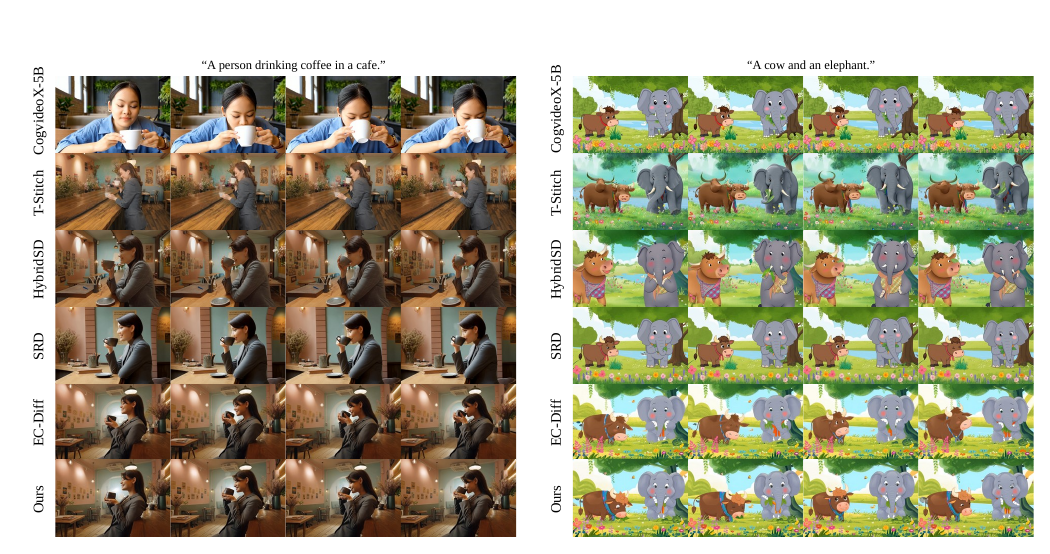}\\[4pt]
    \includegraphics[width=\linewidth]{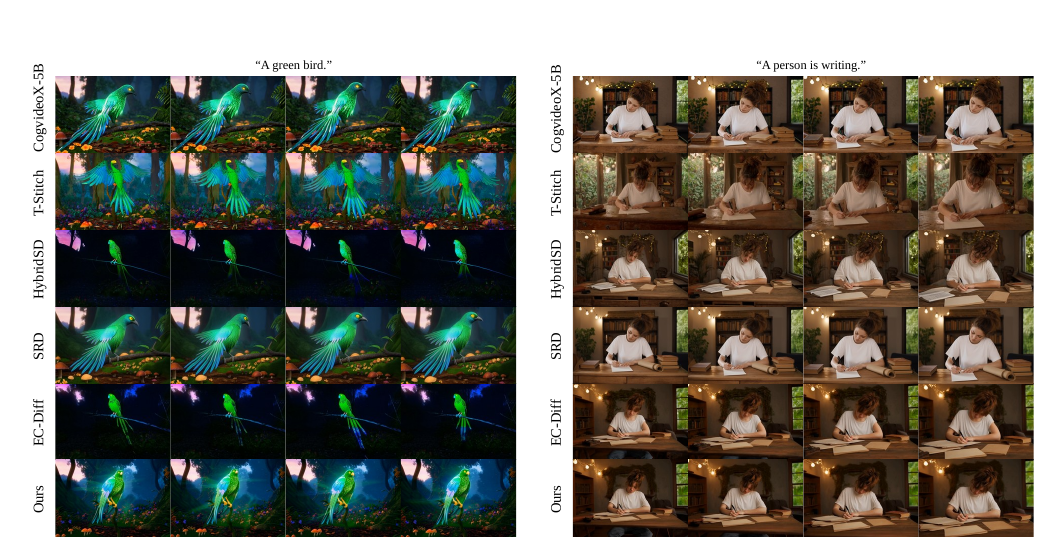}
    \caption{Qualitative results of CogVideoX.}
    \label{fig:supp_cogvideo}
  \end{figure}

  \clearpage

  \begin{figure}[H]
    \centering
    \includegraphics[width=\linewidth]{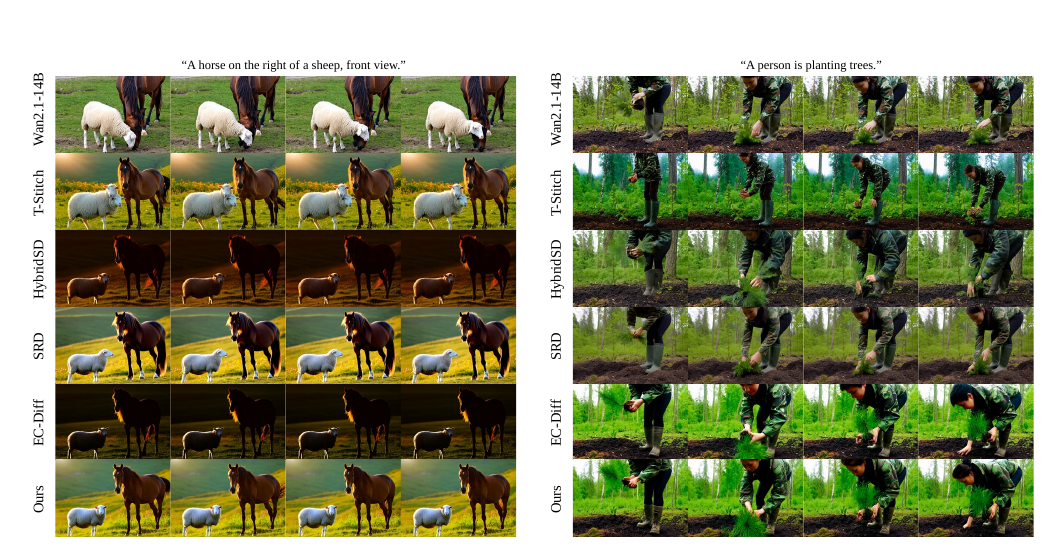}\\[4pt]
    \includegraphics[width=\linewidth]{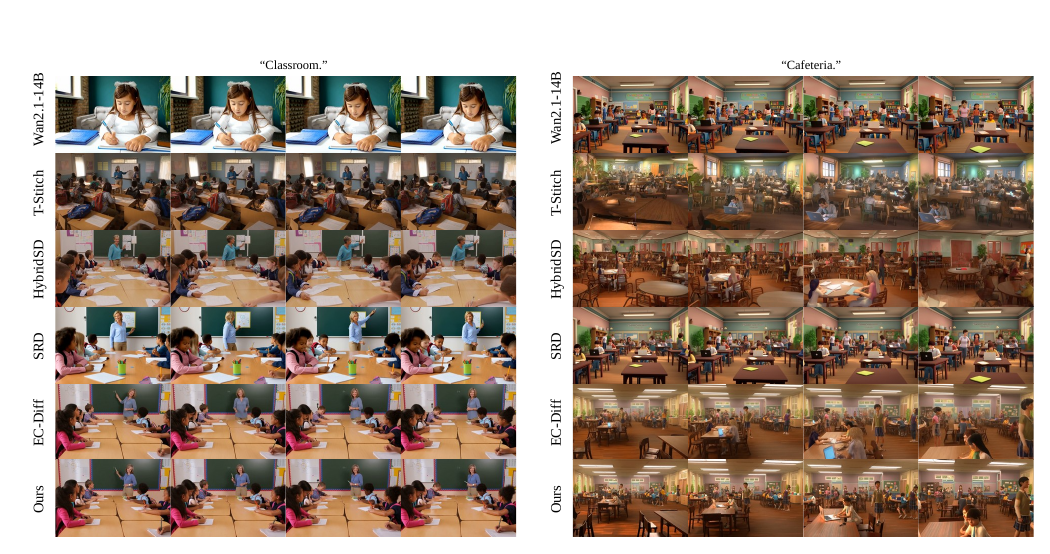}
    \caption{Qualitative results of Wan2.1.}
    \label{fig:supp_wan21}
  \end{figure}

  \clearpage

  \begin{figure}[H]
    \centering
    \includegraphics[width=\linewidth]{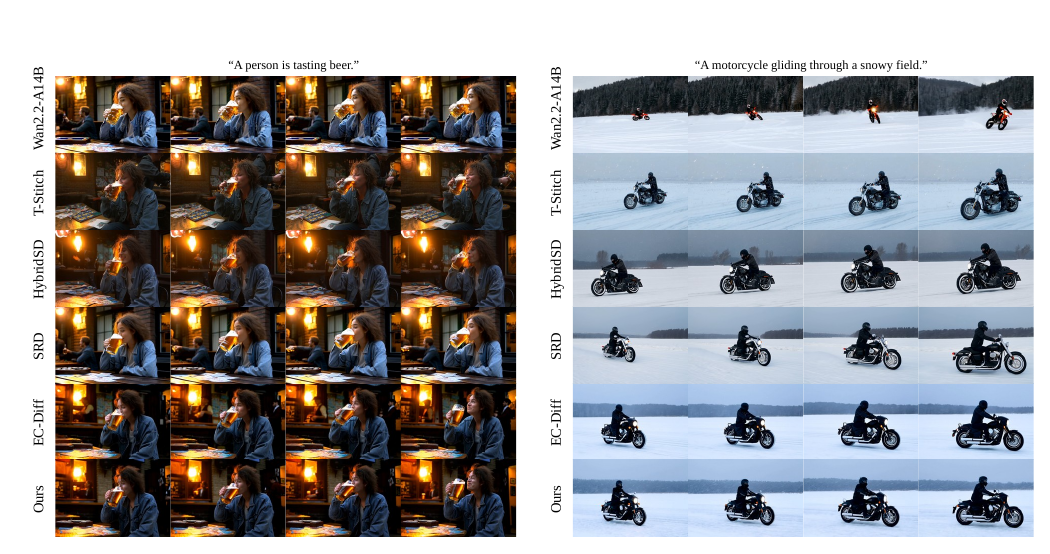}\\[4pt]
    \includegraphics[width=\linewidth]{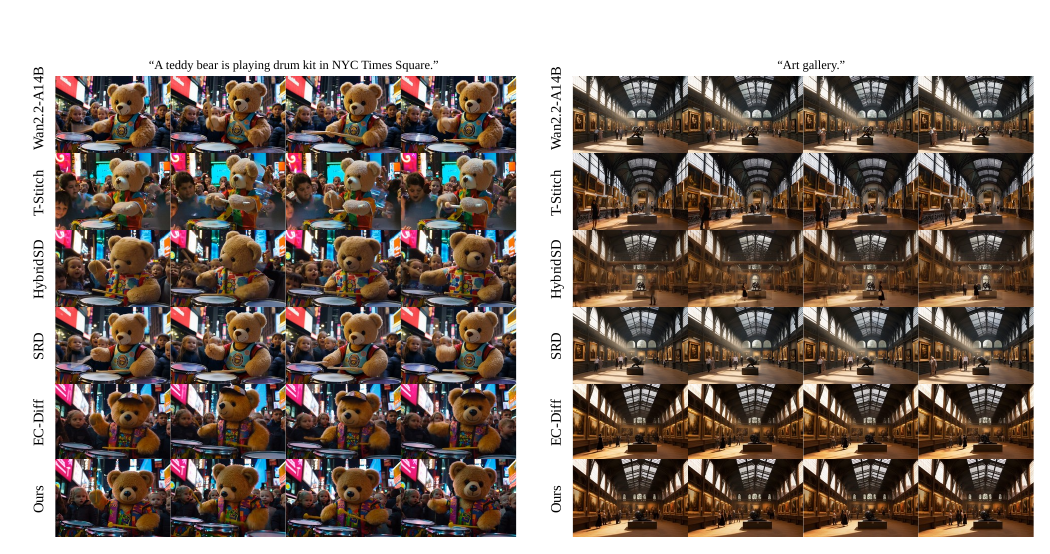}
    \caption{Qualitative results of Wan2.2.}
    \label{fig:supp_wan22}
  \end{figure}
  
  \clearpage

\section{Compatibility with TeaCache}
\label{app:compatibility}
\setcounter{table}{0}\setcounter{figure}{0}
EcoVideo++ allocates computation between large and small models, while TeaCache~\citep{liu2025teacache} reuses intermediate model outputs across denoising steps. We examine their combination on Wan2.1-14B paired with Wan2.1-1.3B. Table~\ref{tab:app-teacache} compares large-only inference and EcoVideo++, each with and without TeaCache, to show how caching changes the quality--latency trade-off of both inference strategies.

\paragraph{Evaluation protocol.}
All four configurations follow the Wan2.1 evaluation protocol in Section~\ref{sec:experiment_setup}. We report mean scores on the full VBench prompt set with \EV{summary}{runs} seeds per prompt shared across methods. The weights for Quality and Semantic are 0.8 and 0.2, respectively. Each video contains 81 frames at $1280\times720$ and 16 FPS, generated in 50 denoising steps on a single NVIDIA H200 GPU with batch size \EV{summary}{batch}. Both EcoVideo++ configurations use $\tau=0.15$. Speedups in Table~\ref{tab:app-teacache} are relative to large-only inference without TeaCache.

\begin{table}[H]
\centering\small
\caption{Combining EcoVideo++ with TeaCache~\citep{liu2025teacache} on Wan2.1-14B/1.3B. Speedup is relative to large-only inference. Bold marks the highest VBench score and the lowest latency among accelerated configurations.}
\label{tab:app-teacache}
\begin{tabular*}{\linewidth}{@{\extracolsep{\fill}}lccc@{}}
\toprule
Method & VBench$\uparrow$ & Latency (s)$\downarrow$ & Speedup$\uparrow$ \\
\midrule
Large-only & \EV{T01}{total} & \EV{T01}{s} & \EV{T01}{speed}$\times$ \\
Large-only + TeaCache & \EV{T31}{total} & \EV{T31}{s} & \EV{T31}{speed}$\times$ \\
EcoVideo++ & \textbf{\EV{T06}{total}} & \EV{T06}{s} & \EV{T06}{speed}$\times$ \\
EcoVideo++ + TeaCache & \EV{T32}{total} & \textbf{\EV{T32}{s}} & \textbf{\EV{T32}{speed}}$\times$ \\
\bottomrule
\end{tabular*}
\end{table}

With TeaCache enabled for both methods, EcoVideo++ achieves a $\EV{summary}{cacheRatio}\times$ speedup over the cached large-only baseline, with a VBench score \EV{summary}{teaGap} lower. Relative to EcoVideo++ without caching, TeaCache reduces latency by \EV{summary}{cacheSave}\%, changing VBench from \EV{T06}{total} to \EV{T32}{total}.

\section{Limitations}
\label{app:limitations}
EcoVideo++ requires a shared latent space between the two models. Temporal segments and spatial object regions are selected adaptively, while the frame and spatial budgets are predefined and control the quality--efficiency trade-off. Future work could extend collaboration across latent spaces and adjust these budgets automatically according to video content and available computation.
\clearpage
\endgroup

\end{document}